\documentclass[11pt]{article}
\usepackage[margin=1in]{geometry}
\usepackage[utf8]{inputenc}
\usepackage[T1]{fontenc}
\usepackage{lmodern}
\usepackage{amsmath,amssymb,amsthm,mathtools}
\usepackage{bm}
\usepackage{booktabs}
\usepackage{multirow}
\usepackage{graphicx}
\usepackage{xcolor}
\usepackage{algorithm}
\usepackage{algpseudocode}
\usepackage[numbers,sort&compress]{natbib}
\usepackage[colorlinks=true,linkcolor=blue!60!black,citecolor=blue!60!black,urlcolor=blue!60!black]{hyperref}
\usepackage[capitalize]{cleveref}

\newtheorem{theorem}{Theorem}
\newtheorem{proposition}{Proposition}
\newtheorem{lemma}{Lemma}
\newtheorem{corollary}{Corollary}
\theoremstyle{definition}
\newtheorem{assumption}{Assumption}
\newtheorem{definition}{Definition}
\theoremstyle{remark}
\newtheorem{remark}{Remark}

\newcommand{\R}{\mathbb{R}}
\newcommand{\E}{\mathbb{E}}
\renewcommand{\P}{\mathbb{P}}
\newcommand{\ind}{\mathbf{1}}
\newcommand{\cC}{\mathcal{C}}
\newcommand{\cX}{\mathcal{X}}
\newcommand{\cY}{\mathcal{Y}}
\newcommand{\cT}{\mathcal{T}}
\newcommand{\simplex}{\Delta_K}
\newcommand{\chat}{\widehat{c}}
\newcommand{\neff}{n^{\mathrm{eff}}}
\DeclareMathOperator*{\argmin}{arg\,min}

\newcommand{\Fvec}{\bm F}          \newcommand{\Fhat}{\widehat{\bm F}} \newcommand{\bw}{\bm w}            \newcommand{\bp}{\bm p}            \newcommand{\bu}{\bm u}            \newcommand{\one}{\bm 1}
\newcommand{\Lk}{\widehat L}       \crefname{assumption}{Assumption}{Assumptions}
\crefname{definition}{Definition}{Definitions}

\title{Class-Conditional Coverage from Label Proportions:\\ PAC Calibration without Instance Labels}

\author{Dario Augusto Borges Oliveira, Yuri F. Saporito \\ School of Applied Mathematics, Getulio Vargas Foundation, Rio de Janeiro, Brazil \\
\texttt{\{dario.oliveira, yuri.saporito\}@fgv.br}}
\date{}

\begin{document}
\maketitle

\begin{abstract}
Learning from label proportions makes it possible to train a classifier when the only labels available describe the composition of a group. Without individual labels, however, it is difficult to assess how often a prediction set contains the true class. We propose CP-LLP, a method that estimates class-conditional coverage from differences in composition across calibration bags. For each candidate class, we observe the fraction of instances in each bag for which the classifier includes that class in the prediction set. Regressing these frequencies on the known bag proportions gives an estimate of coverage from which we select a threshold for each class. Under the standard LLP assumptions and a full-rank proportion matrix, the resulting sets attain the target coverage simultaneously for all classes with a finite-sample PAC guarantee. The precision of calibration depends on an effective sample size determined by bag composition, and we show that the resulting estimation rate is minimax optimal. In 5{,}760 calibrations on Fashion-MNIST, CIFAR-10, SVHN and EuroSAT, empirical coverage never fell more than two percentage points below target for any class, whereas calibration on pseudo-labels missed the target in almost every run. At effective sample sizes above about 800, our prediction sets were within about 10\% in size of those calibrated with individual labels using the same PAC criterion.
\end{abstract}

\section{Introduction}
\label{sec:intro}

Learning from label proportions (LLP) addresses classification problems in which the training data tell us how many instances of each class belong to a group, but leave the individual labels unknown. Differences in class composition across these groups, usually called \emph{bags}, provide supervision for learning to classify individual instances \citep{quadrianto2009estimating,dulac2019deep,scott2020mutual,zhang2022llpfc}.

\begin{figure}[t]
  \centering
  \includegraphics[width=\linewidth]{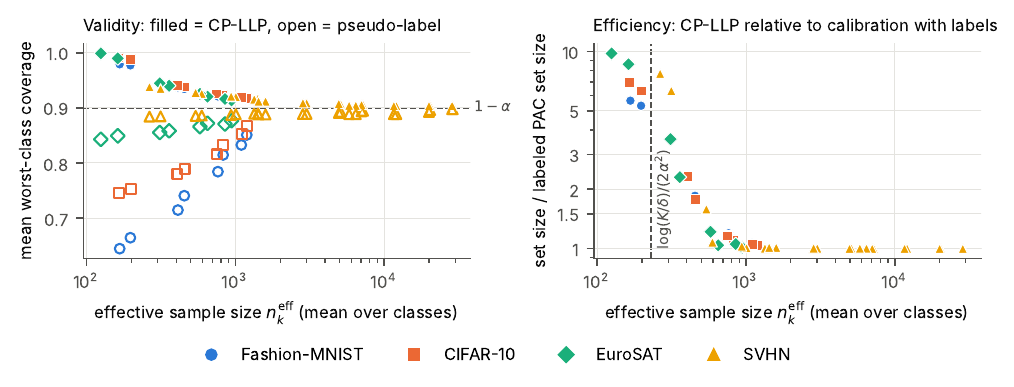}
  \caption{Results on real data ($\alpha=\delta=0.1$, $K=10$). Each point is one design of \cref{sec:protocol} (data set, bag size, composition and calibration size, including SVHN with 100{,}000 and 400{,}000 calibration images), averaged over 60 repetitions; the shift and regional experiments of \cref{sec:failures} are not included. Left: mean worst-class coverage of CP-LLP (filled) and of pseudo-label calibration (open). Right: CP-LLP set size divided by the set size of PAC calibration with the instance labels of the same images. The dashed line marks the sample size at which the Hoeffding slack equals $\alpha$ (\cref{sec:aggregation}).}
  \label{fig:summary}
\end{figure}

The difficulty we consider arises after training, when we want to report a set of plausible classes for each instance. With labeled calibration data, we can measure how often the prediction set contains the true label among instances of a given class and use this information to choose a threshold for that class, as in conformal prediction \citep{vovk2005algorithmic,angelopoulos2023gentle}. If the calibration data also come as bags, we know how many instances belong to each class, but we cannot tell which of them received a set containing their true label. Using the classifier's own pseudo-labels as a reference can conceal precisely the errors we want to measure. In our experiments, calibration on pseudo-labels falls short of the coverage target for at least one class in almost every run (\cref{fig:summary}, left).

Our approach uses the variation in class proportions across bags. Fix a candidate class $k$ and a threshold $t$ for it. We do not know which instances belong to $k$, but we can count, in each bag, how many prediction sets contain $k$. A bag made mostly of class $k$ should have many such sets, and a bag with few instances of $k$ should have few; how the count changes with the proportion of $k$ reveals how often instances of $k$ are covered (\cref{fig:method}). Formally, if the feature distribution within each class is common to all bags, the expected count in bag $b$ is
\begin{equation*}
  \E[S_{bk}(t)]=\sum_{j=1}^K n_{bj}\,F_{k|j}(t),
\end{equation*}
a linear function of the bag's class counts $n_{bj}$. The coefficient $F_{k|j}(t)$ is the probability that an instance of class $j$ receives a set containing $k$, so the coefficient of class $k$ itself is its coverage. We estimate the coefficients by weighted least squares across bags and use a concentration bound on the estimated coverage to choose a threshold for each class. We applied Goodman's ecological regression \citep{goodman1953ecological}, and the same rewriting underlies learning from unlabeled sets with known priors \citep{lu2019minimal,tang2022multiclass}. What is new is its use to calibrate prediction sets, with a guarantee, and a precise account of how much a given collection of bags is needed to succeed.

\paragraph{Contributions.}
\begin{itemize}
  \item \emph{A finite-sample guarantee without instance labels.} Conditional on the realized bag counts and under the usual LLP assumptions of constancy and independence, every class attains coverage of at least $1-\alpha$ with probability at least $1-\delta$ over calibration (\cref{thm:pac}).
  \item \emph{The price of aggregation, with matching lower bounds.} The precision of the rule depends on the bags only through an effective sample size $\neff_k=1/[G^{-1}]_{kk}$, computed from bag sizes and proportions (\cref{def:neff}). For pure bags it is the number of instances of class $k$; for large bags with uniformly random compositions it is smaller by a factor of $K$ (\cref{prop:neff}). No estimator can do better than the rate $1/\sqrt{\neff_k}$ in the worst case, in the i.i.d.\ model and, under stated design conditions, in the fixed-count model (\cref{thm:lower,thm:lower-fixed}).
  \item \emph{Heterogeneity across groups of bags.} When class distributions differ between known groups, we characterize what pooled calibration estimates, give a label-free test for the differences, and show that calibrating within each group restores the guarantee (\cref{prop:pooled,cor:regional,prop:test}).
  \item \emph{Experiments.} On Fashion-MNIST, CIFAR-10, SVHN and EuroSAT with classifiers trained by LLP, ten classes and $\alpha=\delta=0.1$, an effective sample size of a few hundred was enough for informative sets, and at about $800$ their mean size was within about $10\%$ of labeled PAC calibration. Across 5{,}760 calibrations, no class fell more than $0.02$ below the target (\cref{fig:summary,sec:experiments}). We also probe the limits of the constancy assumption on deliberately degraded images and on bags formed by location in a geographic benchmark (\cref{sec:failures,sec:observed}).
\end{itemize}

\Cref{sec:setup} sets up the problem, \cref{sec:unmixing} develops the regression, \cref{sec:calibration} turns it into thresholds, \cref{sec:aggregation} quantifies the cost of observing only proportions, and \cref{sec:regions} treats heterogeneity across regions; related work, experiments and limitations follow in \cref{sec:related,sec:experiments,sec:discussion}.

\section{Setting and goal}
\label{sec:setup}

We first fix notation for the bags, the prediction sets and the target guarantee. \Cref{tab:notation} collects the symbols used throughout.

\paragraph{Bags and proportions.}
Let $\cY=[K]=\{1,\dots,K\}$.
A calibration sample consists of $B$ bags; bag $b$ contains instances $X_{b1},\dots,X_{bN_b}\in\cX$ with unobserved labels $Y_{b1},\dots,Y_{bN_b}$.
We observe only the realized class counts $n_{bj}=\sum_i\ind\{Y_{bi}=j\}$, equivalently the proportions $\bp_b=(n_{b1},\dots,n_{bK})/N_b\in\simplex$, stacked as the rows of $P\in\R^{B\times K}$.
With $D=\mathrm{diag}(N_1,\dots,N_B)$, the matrix
\begin{equation}
  \label{eq:G}
  G=P^\top DP=\sum_{b=1}^BN_b\,\bp_b\bp_b^\top
\end{equation}
summarizes both the sizes and the compositions of the bags. For pure bags it is diagonal, with the class counts on the diagonal; the more the bags mix their classes in similar ways, the closer it is to singular. We call $G$ the \emph{information matrix} because it determines how precisely coverage can be estimated from these bags (\cref{sec:unmixing,sec:aggregation}). Since every $N_b>0$, it is invertible when $P$ has full column rank.

\paragraph{Scores and sets.}
A score $s:\cX\times\cY\to\R$ (lower means more conforming, e.g.\ $s(x,k)=1-\hat\pi_k(x)$ for a classifier $\hat\pi$) is fixed beforehand, in particular trained on bags disjoint from the calibration bags.
For thresholds $\tau\in(\R\cup\{+\infty\})^K$ we use the sets $\cC_\tau(x)=\{k:s(x,k)\le\tau_k\}$.

\begin{assumption}[Constancy]
\label{ass:constancy}
There are distributions $P_1,\dots,P_K$ on $\cX$ such that, conditional on all calibration labels $Y$, the instances are independent and $X_{bi}\mid Y_{bi}=j\sim P_j$ for every bag $b$. Test instances of class $k$ are drawn from $P_k$.
\end{assumption}

This is the standard LLP model \citep{scott2020mutual,zhang2022llpfc} and Goodman's constancy assumption in ecological inference \citep{goodman1953ecological,king1997solution}: the bags may have different class proportions, while the feature distribution within each class remains the same in every bag.
This is a strong assumption, and it also requires independence within bags. In most of our experiments it holds by construction, because bags are formed by sampling instances by label. To examine its limits, we also break it deliberately, by degrading the images of one region (\cref{sec:failures}), and form bags from the locations of EuroSAT images, a geographic benchmark in which distribution shift across places is common and constancy is not imposed (\cref{sec:observed}); \cref{sec:regions} treats heterogeneity across known groups of bags.
When bags are entire populations, such as all pixels of a municipality, the assumption should be read as a superpopulation model.

\begin{assumption}[Design]
\label{ass:rank}
The proportion matrix $P$ has full column rank.
\end{assumption}

We can check the rank condition directly from the observed proportions before calibration. The result in \cref{prop:unbiased} shows what is lost without it.

\paragraph{Two models.}
\Cref{ass:constancy} is the \emph{fixed-count model}: the labels are conditioned on, and the realized counts $n_{bj}$ are known. In the \emph{i.i.d.\ model of LLP}, the labels of bag $b$ are instead i.i.d.\ draws from $\bp_b$, so that its instances are i.i.d.\ from $\sum_jp_{bj}P_j$, and only these nominal proportions are observed; $P$ and $G$ are then built from them. Bound (a) of \cref{thm:pac} holds in both models, bound (b) and \cref{thm:lower-fixed} in the fixed-count model, and \cref{thm:lower} in the i.i.d.\ model. Unless stated otherwise, probabilities are conditional on $Y$, that is, on the realized counts. The distinction matters only for which result holds where; on a first reading, the fixed-count model is the one to keep in mind.

\paragraph{Membership profiles.}
For a class $k$, a threshold $t$ and a class $j$, let $F_{k|j}(t)=P_j\bigl(s(X,k)\le t\bigr)$ be the probability that an instance of class $j$ falls in the set of class $k$, and collect these in the \emph{membership profile}
\[
  \Fvec_k(t)=(F_{k|1}(t),\dots,F_{k|K}(t))\in[0,1]^K.
\]
Its $k$-th entry is the coverage of class $k$,
\begin{equation*}
  c_k(t)=F_{k|k}(t)=P_k\bigl(k\in\cC_\tau(X)\bigr)\quad\text{for any }\tau\text{ with }\tau_k=t,
\end{equation*}
which depends on $\tau$ only through $\tau_k$; the $K$ calibration problems therefore decouple, and we can treat one class at a time.
The other entries say how often instances of other classes have $k$ in their sets. They are nuisance parameters for calibration, but we estimate them along with coverage, and they will give a tighter bound (\cref{sec:calibration}).

\paragraph{Goal.}
Given $\alpha,\delta\in(0,1)$, we want thresholds $\hat\tau$ computed from the bags and $P$ only such that
\begin{equation}
  \label{eq:goal}
  \P\Bigl(c_k(\hat\tau_k)\ge1-\alpha\text{ for all }k\in\cY\Bigm|Y\Bigr)\ge1-\delta,
\end{equation}
the probability being over the calibration instances given their labels. In words: with probability at least $1-\delta$ over the draw of the calibration bags, every class is covered at least a fraction $1-\alpha$ of the time.
This is a training-conditional, class-conditional (Mondrian) guarantee of the PAC type \citep{vovk2012conditional,park2020pac}. It is not the exact validity of conformal prediction, and it holds only under \cref{ass:constancy}. With labeled data it is obtained by calibrating each class on its own instances; here no instance is labeled.

\begin{table}[t]
\centering
\caption{Notation.}
\label{tab:notation}
\small
\begin{tabular}{@{}ll@{\qquad}ll@{}}
\toprule
$n_{bj}$, $N_b$ & class-$j$ count and size of bag $b$ & $S_{bk}(t)$ & members of bag $b$ in the set of class $k$, \eqref{eq:counts} \\
$\bp_b$, $P$ & proportions of bag $b$; rows stacked & $\bw_b=G^{-1}\bp_b$ & instance weights of bag $b$, \eqref{eq:unmix} \\
$G$ & information matrix $P^\top DP$, \eqref{eq:G} & $\Fhat_k(t)$, $\chat_k(t)$ & unmixed profile and coverage \\
$\Fvec_k(t)$ & membership profile of class $k$ & $\neff_k$ & effective sample size $1/[G^{-1}]_{kk}$ \\
$c_k(t)$ & coverage of class $k$, $F_{k|k}(t)$ & $\cT$, $T$ & threshold grid and its size \\
\bottomrule
\end{tabular}
\end{table}

\section{Coverage as a regression on proportions}
\label{sec:unmixing}

\begin{figure}[t]
  \centering
  \includegraphics[width=\linewidth]{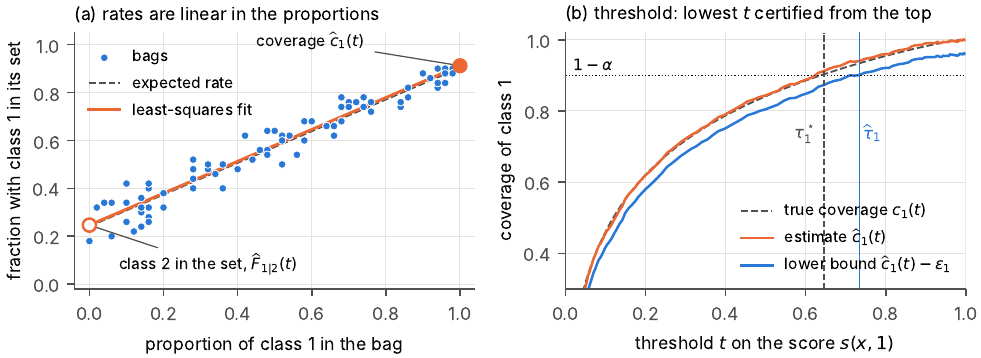}
  \caption{How CP-LLP calibrates one class, on an illustration with two Gaussian classes, $80$ bags of $50$ instances with $\mathrm{Dirichlet}(1,1)$ compositions, $\alpha=\delta=0.1$ and the Hoeffding bound. (a) At a fixed threshold $t$, the fraction of each bag whose set contains class $1$ against the proportion of class $1$ in the bag. The least-squares line (\cref{sec:unmixing}) estimates the coverage $c_1(t)$ at a pure class-$1$ bag (filled dot) and the inclusion rate of class $2$ at a bag without class $1$ (open dot). (b) Repeating the fit at every threshold gives the estimated coverage curve; subtracting the slack gives a lower bound, and the threshold $\hat\tau_1$ is the lowest grid point reached by scanning down while the bound stays above $1-\alpha$ (\cref{sec:calibration}). The oracle threshold $\tau^\star_1$ uses the true curve.}
  \label{fig:method}
\end{figure}

This section turns the intuition of the introduction into an estimator. \Cref{fig:method}(a) shows the idea with two classes: each bag contributes one point, the fraction of its instances whose set contains class $1$, plotted against the proportion of class $1$ in the bag. The points scatter around a straight line. Its height at a pure class-$1$ bag is the coverage of class $1$, and its height at a bag without class $1$ is the rate at which class $2$ enters the set. With $K$ classes, the line becomes a linear regression on the $K$ proportions.

\paragraph{Observable membership counts.}
Fix a class $k$ and a threshold $t$. From the classifier scores alone we can count how many instances in bag $b$ would receive a prediction set containing $k$,
\begin{equation}
  \label{eq:counts}
  S_{bk}(t)=\sum_{i=1}^{N_b}\ind\{s(X_{bi},k)\le t\}.
\end{equation}
Under \cref{ass:constancy}, each instance of class $j$ contributes with probability $F_{k|j}(t)$, so
\begin{equation}
  \label{eq:mixture}
  \E\bigl[S_{bk}(t)\mid Y\bigr]=\sum_{j=1}^Kn_{bj}\,F_{k|j}(t)=N_b\,\bp_b^\top\Fvec_k(t).
\end{equation}
The membership rate $S_{bk}(t)/N_b$ of a bag is thus a linear regression on its proportions, with the membership profile $\Fvec_k(t)$ as coefficient vector and coverage as its $k$-th coefficient. Because the regression uses the realized counts, there is no additional sampling error from estimating bag composition.

\paragraph{Unmixing by weighted least squares.}
A bag of size $N_b$ averages $N_b$ independent indicators, so its rate has variance at most $1/(4N_b)$; weighting each bag by its size, the least-squares fit of the rates on the proportions is
\begin{equation}
  \label{eq:unmix}
  \Fhat_k(t)=\argmin_{\bm\theta\in\R^K}\sum_{b=1}^BN_b\Bigl(\frac{S_{bk}(t)}{N_b}-\bp_b^\top\bm\theta\Bigr)^2=\sum_{b=1}^B\bw_b\,S_{bk}(t),
  \qquad
  \bw_b=G^{-1}\bp_b,
\end{equation}
and the coverage estimate is its $k$-th entry,
\begin{equation}
  \label{eq:chat}
  \chat_k(t)=\sum_{b=1}^B\sum_{i=1}^{N_b}w_{bk}\,\ind\{s(X_{bi},k)\le t\}.
\end{equation}
Every instance of bag $b$ carries the same weight $w_{bk}$, so $\chat_k$ is an empirical distribution function with signed instance weights. The signs have a simple reading. Typically, bags rich in class $k$ get positive weights and count their members; bags poor in class $k$ get negative weights and subtract the members contributed by other classes, which would otherwise inflate the estimate. The same fit also gives the remaining entries of the membership profile: $\hat F_{k|j}(t)$ estimates how often instances of class $j$ have $k$ in their sets, at no extra cost.

\begin{lemma}[Unmixing]
\label{lem:unmix}
Under \cref{ass:constancy,ass:rank}, for every class $k$ and threshold $t$, given $Y$:
\begin{enumerate}
  \item[(i)] \emph{Unbiasedness.} $\E[\Fhat_k(t)\mid Y]=\Fvec_k(t)$; in particular $\E[\chat_k(t)\mid Y]=c_k(t)$. The weights satisfy $\sum_bN_b\bw_b=\one$, so $\chat_k(t)=1$ when every score is at most $t$.
  \item[(ii)] \emph{Error.}
\[
  \chat_k(t)-c_k(t)=\sum_{b,i}w_{bk}\,\xi_{bi}\quad\text{with}\quad \xi_{bi}=\ind\{s(X_{bi},k)\le t\}-F_{k|Y_{bi}}(t).
\]
The terms are independent, have mean zero, and the term of an instance of bag $b$ lies in an interval of length $|w_{bk}|$, with
  \begin{equation}
    \label{eq:norm}
    \sum_{b=1}^BN_b\,w_{bk}^2=[G^{-1}]_{kk},
    \qquad
    \mathrm{Var}\bigl(\chat_k(t)\mid Y\bigr)=\sigma_k^2(t)=\sum_{j=1}^Km_{kj}\,F_{k|j}(t)\bigl(1-F_{k|j}(t)\bigr),
  \end{equation}
  where $m_{kj}=\sum_bn_{bj}w_{bk}^2$ is known. The same decomposition holds for every entry $\hat F_{k|j}(t)$, with $w_{bj}$ in place of $w_{bk}$, so that its squared weights sum to $[G^{-1}]_{jj}$.
  \item[(iii)] \emph{Optimality.} Among the estimators $\sum_b\lambda_bS_{bk}(t)$, $\bm\lambda\in\R^B$, that are unbiased for $c_k(t)$ for every profile $\Fvec_k(t)\in[0,1]^K$, $\chat_k(t)$ minimizes the sum of squared instance weights $\sum_bN_b\lambda_b^2$, whose minimum is $[G^{-1}]_{kk}$, and hence the worst-case variance $\tfrac14\sum_bN_b\lambda_b^2$.
  \item[(iv)] \emph{Least informative direction.} For every $\bu\in\R^K$ with $u_k=1$, $\bu^\top G\bu\ge1/[G^{-1}]_{kk}$, with equality if and only if $\bu=\bu^\star=G^{-1}e_k/[G^{-1}]_{kk}$; moreover $\bp_b^\top\bu^\star=w_{bk}/[G^{-1}]_{kk}$ for every bag.
\end{enumerate}
\end{lemma}

The proof (\cref{app:proofs}) is a Gauss--Markov argument, with optimality in the worst-case sense of (iii) rather than at every profile, since the variance of an indicator depends on the profile; for instance, $\sum_bN_b\bw_b\bp_b^\top=G^{-1}G=I$ gives (i) and $\sum_bN_b\bw_b\bw_b^\top=G^{-1}GG^{-1}=G^{-1}$ gives \eqref{eq:norm}.
When every bag is pure, $\bw_b=e_j/n_j$ for a bag of class $j$, where $n_j$ is the number of class-$j$ instances, and $\chat_k$ is the usual empirical distribution function of the class-$k$ scores.

Full column rank is also necessary for identifying every class from the bag means, and hence for any estimator that is linear in the counts.

\begin{proposition}[Identifiability]
\label{prop:unbiased}
Under \cref{ass:constancy}, if $P$ has full column rank, then for every profile $\Fvec_k(t)\in[0,1]^K$, $c_k(t)$ is determined by the expected counts $\{\E[S_{bk}(t)\mid Y]\}_b$. If instead some $\bu$ with $P\bu=0$ has $u_k\neq0$ and $\Fvec_k(t)\in(0,1)^K$, then $c_k(t)$ is not identified from these means.
\end{proposition}

This identifiability result uses only the expected counts. The variance of a Poisson-binomial count also depends on the membership profile. A nonlinear estimator could therefore use information about the profile that is absent from the means.

\Cref{lem:unmix}(iii) suggests a direct comparison with calibration on labeled instances: the precision of $\chat_k$ is governed by the sum of its squared weights, so we can ask how many labeled instances would give the same sum.

\begin{definition}[Effective sample size]
\label{def:neff}
The effective calibration sample size of class $k$ is
\[
  \neff_k=1/[G^{-1}]_{kk}=\bigl(\sum_bN_bw_{bk}^2\bigr)^{-1}.
\]
\end{definition}

With $n_k$ labeled instances of class $k$, the empirical distribution function weighs each by $1/n_k$, and its squared weights sum to $1/n_k$. By \eqref{eq:norm}, $\chat_k$ therefore has the worst-case variance of labeled calibration with $\neff_k$ instances, and every bound below that depends on the weights only through their squared norm is the labeled bound with $n_k$ replaced by $\neff_k$. By the Cauchy--Schwarz inequality,
\[
  \neff_k\le G_{kk}=\sum_bn_{bk}p_{bk}\le n_k,
\]
the number of class-$k$ instances, with equality throughout if and only if every bag that contains class $k$ is pure. A collection of bags is thus worth at most as much as labeling its class-$k$ instances, and $\neff_k$ says exactly how much less; \cref{sec:aggregation} computes it for common designs.

\section{Calibrated thresholds}
\label{sec:calibration}

The estimate $\chat_k(t)$ is unbiased but noisy, and a threshold chosen where the estimate barely reaches $1-\alpha$ could easily undercover. To choose a threshold safely, we need to know how far the estimate can exceed the true coverage, that is, a lower confidence bound. We compute it on a grid $\cT=\{t_1<\dots<t_T\}$ fixed independently of the calibration data. With the rule below, adding grid points costs nothing in the guarantee, so the grid can be as fine as the scores require; a coarse grid only produces needlessly large sets when scores cluster in a narrow interval.

\paragraph{A sequential rule.}
The rule is illustrated in \cref{fig:method}(b). At the largest threshold every instance includes class $k$ and coverage is $1$; we lower the threshold one grid point at a time and stop as soon as the lower bound no longer certifies coverage $1-\alpha$. Formally, coverage $c_k(t)$ is a distribution function, so it is nondecreasing in $t$, and the thresholds with $c_k(t)\ge1-\alpha$ form an upper set of the grid. Given, for each class $k$ and grid point $t$, a statistic $\Lk_k(t)$ that is a lower confidence bound for $c_k(t)$ at that single point, we scan the grid downwards and stop at the first point that the bound does not certify:
\begin{equation}
  \label{eq:tau}
  \hat\tau_k=\min\bigl\{t_i\in\cT:\Lk_k(t_j)\ge1-\alpha\text{ for all }j\ge i\bigr\}\qquad(\hat\tau_k=+\infty\text{ if }\Lk_k(t_T)<1-\alpha).
\end{equation}
Why is a bound at each single point enough, when the scan looks at many points? Because the scan can go wrong in only one way: to return a threshold with $c_k(\hat\tau_k)<1-\alpha$, it must certify the largest grid point $t^\circ_k$ with $c_k(t^\circ_k)<1-\alpha$, and that point is fixed in advance by the true coverage curve. Pointwise bounds at level $\delta/K$ therefore suffice, and a union over classes gives the goal \eqref{eq:goal}; this is fixed-sequence testing of the hypotheses $c_k(t)<1-\alpha$, as in Learn-then-Test \citep{angelopoulos2025ltt}, and the step from confidence bounds to PAC prediction sets is standard \citep{vovk2012conditional,park2020pac}. When the estimate dips, the scan stops early, which only enlarges the sets. Bands holding simultaneously over the grid, with the smallest certified threshold, would also be valid, at the price of $\log(KT/\delta)$ instead of $\log(K/\delta)$ in the slack.

\paragraph{Two lower bounds.}
By \cref{lem:unmix}(ii), Hoeffding's inequality needs only the squared norm of the weights, which gives the one-sided slack
\begin{equation}
  \label{eq:eps}
  \varepsilon_k=\sqrt{\frac{[G^{-1}]_{kk}\,\log(K/\delta)}2}=\sqrt{\frac{\log(K/\delta)}{2\,\neff_k}},
\end{equation}
the slack of labeled calibration with $\neff_k$ instances.
It treats every indicator as if its variance were $1/4$, which is pessimistic. Near a useful threshold, instances of class $k$ are almost always covered and instances of most other classes almost never include $k$, so $F_{k|j}(t)$ is close to $0$ or $1$ and the variance $\sigma^2_k(t)$ of \eqref{eq:norm} is much smaller. We can bound this variance from the data, because the weights $m_{kj}$ are known and the unknown entries of the profile come out of the same fit \eqref{eq:unmix}.
This gives a variance-adaptive slack in two stages. Split $\delta=\delta_1+\delta_2$, let $L_1=\log(2K^2/\delta_1)$, $L_2=\log(K/\delta_2)$, $M_k=\max_b|w_{bk}|$ and $\beta_j=\sqrt{[G^{-1}]_{jj}L_1/2}$, and set
\begin{gather}
  I_{kj}(t)=\bigl[\pi\bigl(\hat F_{k|j}(t)-\beta_j\bigr),\ \pi\bigl(\hat F_{k|j}(t)+\beta_j\bigr)\bigr],
  \qquad
  \bar\sigma_k^2(t)=\sum_{j=1}^Km_{kj}\max_{x\in I_{kj}(t)}x(1-x),
  \notag\\
  \label{eq:eps-bern}
  \varepsilon^{\mathrm B}_k(t)=\frac{M_kL_2}3+\sqrt{\Bigl(\frac{M_kL_2}3\Bigr)^2+2\,\bar\sigma_k^2(t)\,L_2}.
\end{gather}
Here $\pi(x)=\min\{\max\{x,0\},1\}$ projects onto $[0,1]$, which keeps $I_{kj}(t)$ nonempty even when the signed weights put $\hat F_{k|j}(t)$ outside $[0,1]$, and the maximum of $x(1-x)$ over $[a,b]$ is $\tfrac14$ if $a\le\tfrac12\le b$ and $\max\{a(1-a),b(1-b)\}$ otherwise. In the first stage we construct an interval for each entry of the profile at $t$. In the second we apply Bernstein's inequality using the largest variance consistent with these intervals.

\begin{theorem}[Coverage from proportions]
\label{thm:pac}
Under \cref{ass:constancy,ass:rank}, let $\cT$ and $s$ not depend on the calibration data. The thresholds \eqref{eq:tau} with either lower bound
\begin{equation*}
  \text{(a)}\quad\Lk_k(t)=\chat_k(t)-\varepsilon_k
  \qquad\text{or}\qquad
  \text{(b)}\quad\Lk_k(t)=\chat_k(t)-\varepsilon^{\mathrm B}_k(t)
\end{equation*}
satisfy
\[
  \P\bigl(c_k(\hat\tau_k)\ge1-\alpha\text{ for all }k\in\cY\bigm|Y\bigr)\ge1-\delta.
\]
\end{theorem}

\begin{proof}[Proof of (a)]
Fix $k$. If $c_k(t)\ge1-\alpha$ on the whole grid, any $\hat\tau_k$ is covered ($c_k(+\infty)=1$). Otherwise let $t^\circ_k$ be the largest grid point with $c_k(t^\circ_k)<1-\alpha$. Since $c_k$ is nondecreasing, every grid point above $t^\circ_k$ has coverage at least $1-\alpha$, so $c_k(\hat\tau_k)<1-\alpha$ implies $\hat\tau_k\le t^\circ_k$, which by \eqref{eq:tau} requires $\Lk_k(t^\circ_k)\ge1-\alpha>c_k(t^\circ_k)$, that is,
\[
  \chat_k(t^\circ_k)-c_k(t^\circ_k)>\varepsilon_k.
\]
By \cref{lem:unmix}(ii), $\chat_k(t^\circ_k)-c_k(t^\circ_k)$ is a sum of independent, mean-zero terms in intervals of lengths $|w_{bk}|$, whose squares sum to $[G^{-1}]_{kk}$, and the one-sided Hoeffding inequality \citep{hoeffding1963probability} bounds this probability by
\[
  \exp(-2\varepsilon_k^2/[G^{-1}]_{kk})=\delta/K.
\]
A union bound over the $K$ classes concludes. The same argument applies in the i.i.d.\ model (\cref{app:bernstein}).
\end{proof}

The slack $\varepsilon^{\mathrm B}_k$ in part (b) depends on the calibration data. We account for this dependence in \cref{app:bernstein}, where we prove the result for the fixed-count model only. We use (b) by default, with $\delta_1=\delta/4$; in our simulations its slack at the returned threshold is smaller than \eqref{eq:eps} by a median of $19$--$23\%$. When $\neff_k$ is small and the weights are uneven, the term $M_kL_2/3$ can make it larger, so the choice between (a) and (b) must be made before seeing the calibration data. The procedure costs one $K\times K$ inversion and one pass over the scores (\cref{alg:cpllp}).

\begin{algorithm}[t]
\caption{PAC calibration from label proportions (CP-LLP)}
\label{alg:cpllp}
\begin{algorithmic}[1]
\Require calibration bags $\{X_{bi}\}$ with proportions $P$; score $s$; levels $\alpha,\delta$; grid $\cT$
\State $G\gets\sum_bN_b\bp_b\bp_b^\top$, \quad $\bw_b\gets G^{-1}\bp_b$ for every bag
\For{$k=1,\dots,K$}
  \State $\Fhat_k(t)\gets\sum_b\bw_b\,S_{bk}(t)$ for $t\in\cT$, with $S_{bk}(t)$ from \eqref{eq:counts}; \quad $\chat_k(t)\gets\hat F_{k|k}(t)$
  \State $\hat\tau_k\gets+\infty$
  \For{$t=t_T,t_{T-1},\dots,t_1$}
    \If{$\chat_k(t)-\varepsilon_k(t)<1-\alpha$} \textbf{break} \EndIf
    \State $\hat\tau_k\gets t$
  \EndFor
  \Statex \hspace{\algorithmicindent} with $\varepsilon_k(t)=\varepsilon_k$ from \eqref{eq:eps} or $\varepsilon^{\mathrm B}_k(t)$ from \eqref{eq:eps-bern}
\EndFor
\State \Return $\cC_{\hat\tau}(x)=\{k:s(x,k)\le\hat\tau_k\}$
\end{algorithmic}
\end{algorithm}

\paragraph{Coverage under a change in class proportions.}
Class-conditional coverage transfers to any population with the same class laws, whatever its composition, which is a standard motivation for it \citep{vovk2005algorithmic,podkopaev2021labelshift}. On the event of \cref{thm:pac}, a new instance $(X',Y')$ independent of the calibration data, with label drawn from any composition $\bm q\in\simplex$ (for instance, a municipality's) and $X'\mid Y'=k\sim P_k$, satisfies
\[
  \P(Y'\in\cC_{\hat\tau}(X')\mid\hat\tau)=\sum_kq_k\,c_k(\hat\tau_k)\ge1-\alpha.
\]
The new instance must not have been used for calibration: a municipality whose pixels formed a calibration bag is not covered as stated. Averaged over calibration data, this gives marginal coverage at least $(1-\alpha)(1-\delta)$.

\section{The price of aggregation}
\label{sec:aggregation}

Observing proportions instead of labels has a cost, and this section answers two questions about it. How large is the cost for typical bag designs? And is it a weakness of our estimator, which a cleverer method could avoid, or a property of the data? In bound (a) of \cref{thm:pac}, the cost is fully described by the gap between $\neff_k$ and the number of class-$k$ instances, so the first question is about $\neff_k$ for common designs (\cref{prop:neff}). The second needs a lower bound that holds for every estimator (\cref{thm:lower}).

\begin{proposition}[Effective sample size in three designs]
\label{prop:neff}
\leavevmode
\begin{enumerate}
  \item[(i)] With equal bag sizes $N$, $\neff_k=N/[(P^\top P)^{-1}]_{kk}$.
  \item[(ii)] If every bag is pure (and every class appears in some bag), $\neff_k$ is the number of class-$k$ instances, and CP-LLP with bound (a) is PAC calibration with labels (not the split-conformal rule).
  \item[(iii)] If bag $b$ has counts $\mathrm{Multinomial}(N,\bm\pi_b)$ with $\bm\pi_b$ i.i.d.\ $\mathrm{Dirichlet}(a\one_K)$, $a>0$, then as $B\to\infty$, in probability,
  \begin{equation*}
    \frac{\neff_k}{NB}\to\frac{N+Ka}{K\bigl(N(1+(K-1)a)+a\bigr)}.
  \end{equation*}
  For $a=1$ this is $(N+K)/(K(NK+1))$, so $\neff_k/\E n_k\to(N+K)/(NK+1)$, where $\E n_k=NB/K$ is the expected class-$k$ count; as $N\to\infty$, aggregation costs a factor $K$ in sample size and $\sqrt K$ in slack.
\end{enumerate}
\end{proposition}

\begin{figure}[t]
  \centering
  \includegraphics[width=\linewidth]{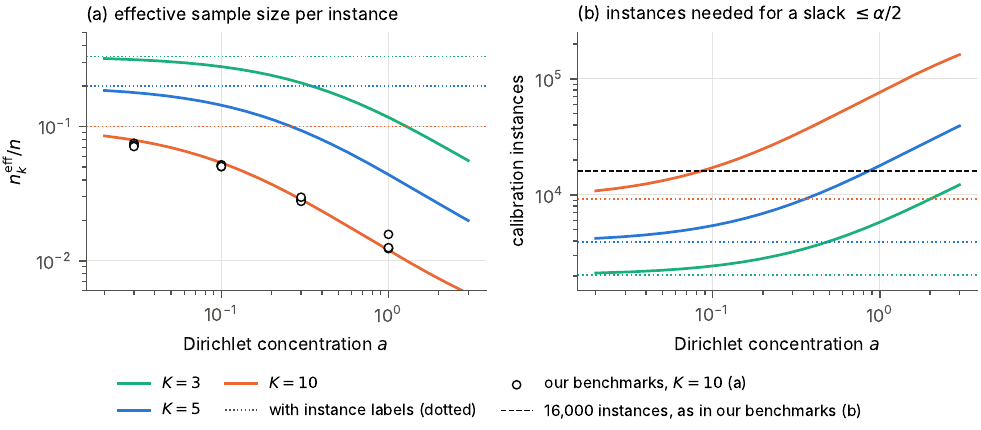}
  \caption{The price of aggregation, for bags of $N=50$ with $\mathrm{Dirichlet}(a\one_K)$ compositions. (a) Effective sample size per calibration instance, $\neff_k/n$, from \cref{prop:neff}(iii) for $K=3$, $5$ and $10$ (solid), the labeled value $1/K$ (dotted), and the realized means of the ten-class benchmarks of \cref{sec:experiments} with $N=50$ (circles). (b) Calibration instances needed for the Hoeffding slack \eqref{eq:eps} to be at most $\alpha/2$, with $\alpha=\delta=0.1$, that is $\neff_k\ge2\log(K/\delta)/\alpha^2$: from proportions (solid) and with instance labels (dotted, $n_k=n/K$). The dashed line marks the $16{,}000$ calibration images of our Fashion-MNIST and CIFAR-10 benchmarks.}
  \label{fig:neff}
\end{figure}

\Cref{fig:neff}(a) plots the limit in (iii) for $K=3$, $5$ and $10$ classes and bags of $50$, together with the realized values of our ten-class benchmarks, which fall on the curve. Two things matter. The first is the concentration $a$: with $a=0.03$ most bags are dominated by one class and, for ten classes, $\neff_k$ is about three quarters of the labeled value $n/K$, while with $a=1$, the uniform compositions common in LLP benchmarks, it is almost a factor of $K$ below it. The second is the number of classes: for uniform compositions the gap to the labeled value is roughly a factor of $K$, so it shrinks quickly when fewer classes are calibrated. With $N=1$ every bag is pure and the limit is $1/K$; for $a=1$, $K=10$ and $N=50$ it is $20\%$ above its value $1/K^2$ for $N\to\infty$, because realized proportions are more spread out than $\bm\pi_b$. For the Fashion-MNIST designs of \cref{tab:fmnist} ($K=10$, $N=50$, $n=16{,}000$) it gives $1{,}267$, $858$ and $192$ for $a=0.03$, $0.1$ and $1$, against realized means of $1{,}193$, $828$ and $197$; the finite pool makes the realized compositions depart slightly from the multinomial ones.

\paragraph{Information about class coverage.}
Could another estimator use the bags better? To answer, we ask how hard it is to tell apart two possible worlds whose coverage of class $k$ differs by a small amount. We consider a perturbation of the class distributions under which the membership profile moves from $\Fvec_k(t)$ to $\Fvec_k(t)+h\bu$. The resulting change in coverage is $hu_k$, and by \eqref{eq:mixture} the corresponding change in the expected membership rate of bag $b$ is $h\,\bp_b^\top\bu$. For perturbations that change each class law only through the mass it puts on $\{x:s(x,k)\le t\}$, as in the proof below, the bags of the i.i.d.\ model of LLP carry information about the perturbation only through these mean shifts, in the amount
\[
  h^2\sum_bN_b(\bp_b^\top\bu)^2=h^2\,\bu^\top G\bu
\]
up to a constant factor. In fact, at $\Fvec_k(t)=\tfrac12\one$ the Fisher information of the membership indicators about the profile is exactly $4G$ in this model, so the efficient information about $c_k(t)$ is $4\neff_k$ and the Cram\'er--Rao bound $1/(4\neff_k)$ equals the worst-case variance of $\chat_k(t)$ (\cref{lem:unmix}(iii)); this is why $G$ is the information matrix.

By \cref{lem:unmix}(iv), the least information that the bags carry about a unit change of coverage, $\min_{u_k=1}\bu^\top G\bu$, is exactly $\neff_k$, attained in the direction $\bu^\star=G^{-1}e_k/[G^{-1}]_{kk}$, which moves the mean rate of each bag in proportion to the weight of the estimator on that bag: $\bp_b^\top\bu^\star=\neff_kw_{bk}$.

So $\neff_k$ plays two roles: it is the inverse squared weight norm of the minimum-norm unbiased estimate of coverage (\cref{lem:unmix}(iii)), whose worst-case variance is $1/(4\neff_k)$, and the least information that the bags carry about a unit change of coverage. The first role gives the slack of \cref{thm:pac}; the second gives a matching lower bound, by a two-point argument in the direction $\bu^\star$. Let $L=\log(1/(4\delta))$.

\begin{theorem}[Minimax lower bound, i.i.d.\ model]
\label{thm:lower}
In the i.i.d.\ model of \cref{sec:setup}, under \cref{ass:rank}, fix $k$, a threshold $t$ such that $\{x:s(x,k)\le t\}$ and its complement are nonempty, and $\delta\in(0,1/4)$. If $\neff_k\ge6L\lVert\bu^\star\rVert_\infty^2$, which holds whenever $\min_j\neff_j\ge6L$, every estimator $\hat c$ computed from the bags and $P$ satisfies
\begin{equation*}
  \sup_{P_1,\dots,P_K}\P\Bigl(|\hat c-c_k(t)|\ge\sqrt{3/32}\,\sqrt{L/\neff_k}\Bigr)\ge\delta.
\end{equation*}
\end{theorem}

The proof (\cref{app:lower}) builds two models whose profiles differ by $h\bu^\star$, reduces the bags to their membership counts by sufficiency, and bounds their Kullback--Leibler divergence by $\tfrac83h^2\,\neff_k$ before applying the Bretagnolle--Huber inequality.
Bound (a) of \cref{thm:pac} also holds in the i.i.d.\ model, so in that model the slack and the lower bound match up to constants.
In the fixed-count model of our guarantee, knowing the realized counts is slightly more information: it reduces the variance of each bag's membership count below the binomial one. \Cref{thm:lower-fixed} in \cref{app:lower} shows that, under conditions on the design that hold in balanced designs of the sizes used in our experiments whenever the sets are informative, the same rate holds there, because the extra information enters only at fourth order in the perturbation, against second order for the bag means.

For a given design, no estimator can improve the $1/\sqrt{\neff_k}$ rate in the worst case over $P_1,\dots,P_K$; improving the rate requires changing the design $P$. Both theorems are worst-case bounds at a fixed threshold, attained near $c_k(t)=\tfrac12$, not lower bounds on the size of sets returned by a valid rule near $c_k=1-\alpha$, and the slack of bound (a) exceeds them by a constant factor: about $3.7$ for one class at $\delta=0.1$, the level of our experiments, and $5.2$ with the union over $K=10$ classes.

\paragraph{When are the sets informative?}
The thresholds are informative only when the slack is well below $\alpha$; with the Hoeffding slack this requires
\[
  \neff_k\gg\log(K/\delta)/(2\alpha^2),
\]
about $230$ for $K=10$ and $\alpha=\delta=0.1$, whatever the grid. With uniformly random compositions $\neff_k\approx n/K^2$ for $n$ calibration instances, so the requirement grows with the square of the number of classes, while concentrated compositions bring it down towards the labeled case. \Cref{fig:neff}(b) turns this into a calibration budget for a slack of $\alpha/2$. With ten classes, it takes about $12{,}000$ instances with concentrated compositions ($a=0.03$) and about $77{,}000$ with uniform ones ($a=1$), against about $9{,}000$ with labels. With three classes, it takes $2{,}000$--$6{,}000$, close to the $2{,}000$ needed with labels. Calibrating fewer classes from proportions helps as much as choosing better bags. When bags can be chosen, for instance by grouping municipalities, the choice should maximize $\min_k\neff_k$.

\section{When constancy holds only within regions}
\label{sec:regions}

Bags collected under different conditions, for example by different sensors or in different places, may have different feature distributions even for instances of the same class. Constancy then fails for the bags as a whole, but it may still hold within known groups of bags, which we call regions. This section asks three questions: what pooled calibration estimates when the regions differ, how to restore the guarantee, and whether the differences can be detected without labels.

\begin{assumption}[Regional constancy]
\label{ass:regional}
The bags are partitioned into known regions $r=1,\dots,R$, and \cref{ass:constancy} holds within each region with laws $P^{(r)}_1,\dots,P^{(r)}_K$ that may differ across regions; $\Fvec^{(r)}_k$, $F^{(r)}_{k|j}$ and $c^{(r)}_k$ are defined accordingly.
\end{assumption}

Let $P_r$ and $D_r$ hold the rows of region $r$, so that $G=\sum_rG_r$ with $G_r=P_r^\top D_rP_r$.

\begin{proposition}[What pooling estimates]
\label{prop:pooled}
Under \cref{ass:regional}, the pooled fit \eqref{eq:unmix} satisfies
\begin{equation*}
  \E\bigl[\Fhat_k(t)\mid Y\bigr]=\sum_{r=1}^RA^{(r)}\,\Fvec^{(r)}_k(t),
  \qquad
  A^{(r)}=G^{-1}G_r,
  \qquad
  \sum_{r=1}^RA^{(r)}=I.
\end{equation*}
\end{proposition}

One might expect pooling to estimate an average of the regional coverages. That is true only in a special case. The pooled profile is a matrix-weighted combination of the regional profiles, with weights that sum to $I$ but can have negative entries. Its $k$-th entry, the pooled coverage, therefore mixes in the curves of other classes through the off-diagonal entries of $A^{(r)}$, which sum to zero over regions but need not vanish region by region. They do vanish when $G_r\propto G$, for instance when every region has the same mix of compositions. Then $A^{(r)}=\gamma_rI$ with $\gamma_r\ge0$ and $\sum_r\gamma_r=1$, the pooled coverage is the average $\sum_r\gamma_rc^{(r)}_k(t)$, and pooled calibration with bound (a) guarantees this average, though not the coverage of each region. In general, however, the pooled coverage can lie above the coverage of every region, and pooled thresholds then undercover all of them. In our synthetic study this happens when the heterogeneity is correlated with the composition, for example when a class is both more frequent and different in one region (\cref{app:synthetic}). The safe course is to calibrate each region separately.

\begin{corollary}[Region-conditional coverage]
\label{cor:regional}
Under \cref{ass:regional}, if each $P_r$ has full column rank, running \cref{alg:cpllp} separately in each region at level $\delta/R$ gives $c^{(r)}_k(\hat\tau^{(r)}_k)\ge1-\alpha$ for every class and region with probability at least $1-\delta$.
\end{corollary}

Each region needs enough bags with varied compositions for its own $\neff_k$ to be useful, so separate calibration costs precision (\cref{app:synthetic}). If a class is absent from a region, we omit it and restrict the regional coverage claim to the classes present. Since a separate fit estimates the full membership profile for each region, we can also test for differences across regions using only bag proportions and scores. By \cref{lem:unmix}(ii) and Hoeffding's inequality, the intervals $\hat F^{(r)}_{k|j}(t)\pm\beta^{(r)}_j$ with half-width
\[
  \beta^{(r)}_j=\sqrt{[G_r^{-1}]_{jj}\log(2RK^2T/\delta)/2}
\]
are simultaneously valid over $(r,j,k,t)$ with probability at least $1-\delta$.

\begin{proposition}[A label-free test of constancy across regions]
\label{prop:test}
Under \cref{ass:regional}, if each $P_r$ has full column rank, rejecting $H_0$: $\Fvec^{(r)}_k(t)=\Fvec^{(r')}_k(t)$ for all $r,r',k$ and $t\in\cT$ when two regions' intervals are disjoint for some $(j,k,t)$ has level at most $\delta$.
\end{proposition}

Under constancy, the regional profiles agree at every threshold on the grid. The null hypothesis requires only this agreement and is therefore weaker than constancy. A rejection is thus evidence, at level $\delta$, that the regions differ; since \cref{ass:constancy} for the pooled bags implies both \cref{ass:regional} and $H_0$, it is also evidence against pooled constancy, whether the cause lies between regions or within them. A non-rejection is not conclusive, since the test's power is limited by the same regional effective sample sizes, and it says nothing about heterogeneity within a region. We therefore favor separate calibration when the regions are known.

\section{Related work}
\label{sec:related}

\paragraph{Learning from label proportions and ecological inference.}
Since the formulation of LLP by \citet{quadrianto2009estimating}, much of the work in this area has focused on how to train a classifier. Existing methods match bag-level predictions to proportions \citep{dulac2019deep}, add contrastive objectives \citep{larosa2022prototypical} or reduce LLP to label noise \citep{scott2020mutual,zhang2022llpfc}. One application of these methods is crop type mapping from regional statistics \citep{larosa2023croptype}. \citet{havaldar2024bp} compute label marginals by belief propagation and \citet{hernandez2019evaluation} approximate evaluation metrics from proportions without a guarantee on these estimates. These approaches leave open the question of how to calibrate uncertainty.
When unlabeled sets differ only in known class priors, risks can be rewritten as unbiased combinations of set-level risks \citep{lu2019minimal,tang2022multiclass}; our estimator applies the same algebra to set membership. Recovering individual quantities from aggregates is ecological inference: ecological regression \citep{goodman1953ecological} identifies them under constancy, and the method of bounds \citep{duncan1953alternative,king1997solution} gives intervals without it, a natural route to guarantees under non-constancy.

\paragraph{Calibration with weak or no labels.}
Class-conditional and training-conditional validity are classical \citep{vovk2005algorithmic,vovk2012conditional}. Class-specific coverage goes back to Mondrian conformal prediction and to the least-ambiguous set-valued classifiers of \citet{sadinle2019least}, whose oracle sets also threshold each class separately; \citet{podkopaev2021labelshift} note that such coverage is robust to label shift. PAC prediction sets make the high-probability form explicit \citep{park2020pac}, and recent work handles many classes \citep{ding2023classconditional} or macro-coverage \citep{bhattacharyya2026macro}. All of these calibrate on labeled data.
Label-shift methods invert a confusion matrix estimated from labeled source data \citep{lipton2018bbse,podkopaev2021labelshift,si2024pac}. \citet{han2026labelcomplexity} show that labeled source data and unlabeled target data cannot give class-conditional validity under unrestricted shift without inflating the sets, because different target laws produce the same observable data. In our setting, the observed proportions provide additional information about the target population. When they have full rank they identify the class-conditional laws, $\neff_k$ plays the role of the per-class label count, and \cref{thm:lower,thm:lower-fixed} are the matching lower bounds.
Conformal methods for set-valued \citep{javanmardi2023partial,cauchois2024weak} or ambiguous \citep{stutz2023ambiguous} labels still need information about each instance, and calibration on pseudo-labels \citep{angelman2025sourcefree} gives no guarantee for the true labels.

\paragraph{Calibration under label contamination.}
\citet{sesia2025adaptive} calibrate under random label contamination with a known $K\times K$ matrix $M$, unmixing empirical CDFs through $V=M^{-1}$. With the reduction of \citet{zhang2022llpfc}, which turns each group of $K$ bags into a noisy-label problem with $M$ given by the group's proportions, this yields an \emph{adapted} baseline for our setting (\cref{sec:protocol}); the combination across groups is ours. The resulting procedure differs from ours in three respects. First, the reduction inverts many small, often ill-conditioned systems, whereas we solve one weighted least-squares problem over all bags, which gives the minimum-norm unbiased combination. Second, their finite-sample correction grows with the off-diagonal $\ell_1$ norm of a row of $V$ divided by the square root of the smallest noisy-class count \citep[Eqs.~17--18]{sesia2025adaptive}, while our slack is $\sqrt{[G^{-1}]_{kk}}$ up to logarithms. Third, their label-conditional guarantee holds in expectation over the calibration data, whereas ours is PAC. Replacing their inverse by a size-weighted pseudo-inverse over all bags gives our estimator. Our analysis provides a PAC guarantee for this estimator and establishes the optimal worst-case rate of its slack in $\neff_k$. We also examine its performance under realistic bag designs and when the calibration assumptions are violated.

\section{Experiments}
\label{sec:experiments}

\subsection{Protocol}
\label{sec:protocol}

We evaluated CP-LLP on four image classification data sets, each with $K=10$ classes. For training, we used fixed bags of 64 images with $\mathrm{Dirichlet}(\bm1)$ compositions and fit each classifier by minimizing the KL divergence between predicted and observed bag proportions. Labels are used only to form these bags. On CIFAR-10, SVHN and EuroSAT (Sentinel-2 land cover, RGB) the classifier is a ResNet-18, with test accuracy $87.2\%$, $96.6\%$ and $95.3\%$; on Fashion-MNIST it is a random-feature model ($84.8\%$). Calibration and evaluation images come from pools disjoint from the training images. For SVHN, calibration bags are drawn from the \texttt{extra} split and evaluation uses 50{,}000 held-out \texttt{extra} images; \cref{sec:failures} explains why. Details are in \cref{app:details}.

Calibration bags were formed separately from the training bags, so that we could control their compositions. We repeated each design 60 times. In each repetition we drew $n$ calibration images from the pool and grouped them into bags of $N\in\{50,200\}$ images, with compositions drawn from $\mathrm{Dirichlet}(a\bm1)$, $a\in\{0.03,0.1,0.3,1\}$. The methods see only the realized proportions. We use $n=16{,}000$ for Fashion-MNIST and CIFAR-10, $12{,}960$ for EuroSAT and $20{,}000$, $100{,}000$ or $400{,}000$ for SVHN, with $\alpha=\delta=0.1$ and a grid of 201 thresholds: $0$, $1$, and $\sigma(\ell)$ for 199 values of $\ell$ evenly spaced on $[-12,12]$, where $\sigma$ is the logistic function. 

We compare four methods. \emph{CP-LLP} is \cref{alg:cpllp} with the variance-adaptive bound of \cref{thm:pac}(b); results with the Hoeffding bound (a) are in \cref{app:details}. The \emph{pseudo-label} baseline calibrates with the classifier's predictions. It weights each instance by the bag-tilted posterior $\propto(1-s(x,k))\,p_{bk}$ and takes the smallest threshold whose weighted coverage reaches $1-\alpha$. The \emph{adapted composition} baseline is the closest route in the literature. It groups the bags into sets of $K$, treats each group as a noisy-label problem \citep{zhang2022llpfc}, and applies the per-class correction of \citet{sesia2025adaptive} within each group. To combine the groups we use inverse-variance weights and add the corrections in quadrature; this step is ours, favors the baseline and carries no guarantee (\cref{app:composition}). Two references use the instance labels of the same calibration images: \emph{labeled PAC} applies our PAC rule to each class separately, and \emph{split conformal} takes the usual class-conditional order statistic, whose guarantee holds only on average over calibration sets.

We measure per-class coverage on the evaluation images and say that a repetition \emph{fails} if some class falls below $0.9$. The minimum of ten estimated coverages is biased downwards by sampling error, so we also count failures with a tolerance of $0.02$. Labeled PAC calibration is valid by construction, and its raw failure rate shows how large this effect is in each data set. EuroSAT has only 2{,}700 evaluation images, so each repetition is also evaluated on the 3{,}240 pool images it did not draw, which are independent of its calibration. Repetitions resample one fixed pool with one network, so they are not independent runs of the whole pipeline.

\subsection{Validity and efficiency}

\begin{table}[t]
\centering
\caption{Classifiers trained by LLP, bags of $N=50$, $\alpha=\delta=0.1$, 60 repetitions per row; SVHN with 20{,}000 calibration images. $\neff$ is the mean over classes. Pseudo-label: mean worst-class coverage / failure rate, raw and with tolerance $0.02$. Other columns: mean set size. CP-LLP never fails with the tolerance; split conformal is not PAC and leaves some class below $0.9$ in most repetitions. The $\mathrm{Dirichlet}(\bm1)$ designs ($\neff\approx160$--$310$) give near-trivial CP-LLP sets and are in \cref{app:details}.}
\label{tab:main}
\footnotesize\setlength{\tabcolsep}{3.5pt}
\begin{tabular}{llrccccc}
\toprule
& & & & & & \multicolumn{2}{c}{With labels} \\
\cmidrule(lr){7-8}
Data & Dir & $\neff$ & Pseudo-label & Adapted comp. & CP-LLP & PAC & Split \\
\midrule
Fashion-MNIST & 0.03 & 1193 & 0.85 / 1.00, 1.00 & 9.98 & 1.58 & 1.53 & 1.37 \\
              & 0.1 & 828 & 0.81 / 1.00, 1.00 & 10.00 & 1.70 & 1.53 & 1.36 \\
              & 0.3 & 454 & 0.74 / 1.00, 1.00 & 10.00 & 2.83 & 1.53 & 1.36 \\
\midrule
CIFAR-10      & 0.03 & 1199 & 0.87 / 1.00, 0.98 & 9.96 & 1.37 & 1.32 & 1.17 \\
              & 0.1 & 826 & 0.83 / 1.00, 1.00 & 10.00 & 1.45 & 1.32 & 1.17 \\
              & 0.3 & 456 & 0.79 / 1.00, 1.00 & 10.00 & 2.34 & 1.32 & 1.17 \\
\midrule
EuroSAT       & 0.03 & 943 & 0.88 / 1.00, 0.65 & 9.99 & 0.99 & 0.98 & 0.93 \\
              & 0.1 & 650 & 0.87 / 1.00, 0.82 & 10.00 & 1.02 & 0.98 & 0.93 \\
              & 0.3 & 359 & 0.86 / 1.00, 1.00 & 10.00 & 2.25 & 0.98 & 0.93 \\
\midrule
SVHN          & 0.03 & 1418 & 0.89 / 0.97, 0.08 & 9.99 & 0.93 & 0.93 & 0.91 \\
              & 0.1 & 1007 & 0.89 / 1.00, 0.15 & 10.00 & 0.94 & 0.93 & 0.91 \\
              & 0.3 & 594 & 0.89 / 1.00, 0.25 & 10.00 & 1.00 & 0.93 & 0.91 \\
\bottomrule
\end{tabular}
\end{table}

\begin{figure}[t]
  \centering
  \includegraphics[width=\linewidth]{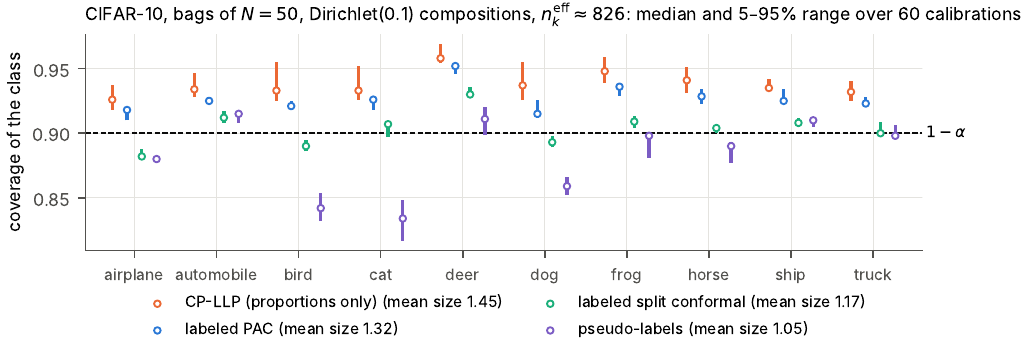}
  \caption{Coverage of each CIFAR-10 class over 60 calibrations (bags of $N=50$, $\mathrm{Dirichlet}(0.1)$ compositions, $16{,}000$ calibration images, $\alpha=\delta=0.1$): median (circle) and 5--95\% range (bar), evaluated on the $10{,}000$ test images. CP-LLP uses only bag proportions; labeled PAC and split conformal use the instance labels of the same calibration images.}
  \label{fig:perclass}
\end{figure}

\Cref{fig:summary,tab:main} summarize 5{,}760 CP-LLP calibrations on real data: four data sets, two bag sizes, four concentrations, two slacks and 60 repetitions, plus two larger calibration sizes for SVHN. Before turning to the summaries, \cref{fig:perclass} looks inside one design, CIFAR-10 with $\mathrm{Dirichlet}(0.1)$ compositions ($\neff_k\approx830$), class by class. In all 60 calibrations every class covered by CP-LLP stays above $0.9$; the lowest coverage of any class in any calibration is $0.911$. Labeled PAC calibration of the same images behaves the same way with smaller sets. Split conformal calibration with labels, whose guarantee holds only on average over calibration sets, leaves airplane, bird and dog below $0.9$ in nearly every calibration. Pseudo-labels miss the target for seven of the ten classes, with median coverage $0.84$ for bird and $0.83$ for cat.

The same picture holds across all designs. Only six of the 5{,}760 calibrations yielded empirical coverage below $0.9$ for any class. All six occurred on EuroSAT, and in each case the shortfall was at most $0.02$. There, with about 590 evaluation images per class, sampling error is large enough that labeled PAC calibration, whose true failure rate is at most $10\%$ by construction, also falls below $0.9$ in $8$--$27\%$ of the repetitions. Pseudo-label calibration, by contrast, fails in every repetition on Fashion-MNIST, CIFAR-10 and EuroSAT, usually by far more than the tolerance (mean worst-class coverage $0.64$--$0.88$). Its smaller sets thus come at the expense of class coverage. On SVHN, where the network is very accurate, it still fails in almost every repetition, but by a small margin (worst class $0.88$--$0.90$), with sets as large as those of split conformal with labels.

What CP-LLP pays for its validity is set size, and how much it pays depends on the effective sample size, as \cref{sec:aggregation} predicts. At $\neff_k$ of about $800$ and above, CP-LLP sets are within about $10\%$ of those of labeled PAC calibration on the same images: $1.45$ against $1.32$ labels on CIFAR-10 and $1.70$ against $1.53$ on Fashion-MNIST at $\neff_k\approx830$, and already $1.02$ against $0.98$ on EuroSAT at $\neff_k\approx650$. Below that the gap grows quickly, by $8$--$85\%$ at $\neff_k\approx450$--$600$ depending on the data set. With 100{,}000 and 400{,}000 SVHN images ($\neff_k$ up to $29{,}000$) it nearly disappears ($0.91$--$0.93$ labels against $0.91$--$0.92$). On every data set the sets become informative between $\neff_k\approx300$ and $600$, just above the value $230$ at which the Hoeffding slack reaches $\alpha$ (\cref{sec:aggregation}; \cref{fig:summary}, right). Mean sizes below one reflect empty sets, returned when no class score falls below its threshold. The adapted composition baseline is far from all of this: it includes at least $9.6$ of the ten labels on average in every design except SVHN with 400{,}000 images, where it reaches $2.7$--$9.2$ labels. Inverting many small $K\times K$ systems wastes most of the information that a single weighted least-squares fit over all bags uses (\cref{app:synthetic}).

The synthetic study, over 120 designs with Gaussian classes ($K\in\{3,10\}$, 200 repetitions each, exact coverages; \cref{app:synthetic}) tells the same story in a setting where coverages are known exactly. CP-LLP fails in at most $1\%$ of the repetitions with either slack, and pseudo-labels fail in all of them. Under $\mathrm{Dirichlet}(\bm1)$ compositions, the slack of CP-LLP exceeds that of labeled calibration by close to the factor $\sqrt{(NK+1)/(N+K)}$ that \cref{prop:neff} predicts (about $\sqrt K$ for large bags), and sets become informative near $\neff_k\approx\log(K/\delta)/(2\alpha^2)$ for CP-LLP and labeled calibration alike.

\subsection{Bags with observed compositions}
\label{sec:observed}

So far we chose the distribution of bag compositions ourselves, which let us vary the effective sample size, and constancy held by construction. EuroSAT lets us drop both choices: its image coordinates let us form bags by location, so that neither the class proportions nor the class distributions within a bag are set by us. We divide the map into $25$~km cells, and the images in each cell form a bag; across 362 cells, the effective sample size ranges from $89$ to $617$ across classes. We calibrated on half the images from each cell and evaluated on the remaining images. Constancy is not imposed here, and the label-free test of \cref{prop:test} indeed rejects it across UTM zones in every repetition. Even so, CP-LLP and labeled PAC calibration attained similar mean worst-class coverage ($0.926$--$0.927$), but the CP-LLP sets contained $3.02$ classes on average, compared with $1.12$ for labeled PAC, mostly because two classes had effective sample sizes below about $230$, where sets start to become informative (\cref{sec:aggregation}). With compositions as they occur, coverage held, and the cost of using proportions showed in set size. \Cref{app:observed-bags} gives the sampling protocol and the results when entire cells are held out.

\subsection{When the assumptions fail}
\label{sec:failures}

The guarantee holds for the population that generated the calibration bags, and SVHN shows how easily that condition can be broken. Its \texttt{extra} split is easier than its test split: the same network reaches $98.3\%$ accuracy on the first and $96.6\%$ on the second. When we calibrate on \texttt{extra} and evaluate on the test split, every method shows undercoverage. Labeled PAC and split conformal calibration drop to a worst-class coverage of $0.78$--$0.82$ in every repetition, and CP-LLP fails as well in most designs where its sets are informative. With or without labels, a guarantee holds only for the population that generated the calibration bags.

A different way for the assumptions to fail is heterogeneity across known regions. To test \cref{sec:regions} with a real network, we split 200{,}000 SVHN \texttt{extra} images into two regions and degrade the images of the second, as a different sensor or atmosphere might: a Gaussian blur of standard deviation $1.5s$ pixels and contrast reduced by the factor $1-s/2$, applied either to class $0$ alone or to every class. The network, retrained with a second seed (which reproduces \cref{tab:main}), never sees degraded images. Each region keeps 25{,}000 images for evaluation and draws 50{,}000 per repetition into bags of $N=50$. Compositions are $\mathrm{Dirichlet}(0.1)$ in both regions or, in the correlated design, $\mathrm{Dirichlet}(0.1\,a)$ in the second region with $a_0=4$ and $a_j=1$ otherwise. We run 200 repetitions.

\begin{table}[t]
\centering
\caption{Two regions of SVHN images, the second degraded, $\alpha=\delta=0.1$, 200 repetitions, mean $\neff_k\approx2{,}250$--$2{,}550$ per region. Worst: smaller of the two regions' mean worst-class coverage. Fail: fraction of repetitions with some class below $0.9$ in some region, raw / with tolerance $0.02$. Test: rejection rate of \cref{prop:test}. Pooled labels: PAC calibration with instance labels of both regions together. Labels, last column: region-wise PAC calibration with instance labels.}
\label{tab:regions-real}
\footnotesize\setlength{\tabcolsep}{3pt}
\begin{tabular}{llcccccc}
\toprule
& & & \multicolumn{2}{c}{Pooled (worst / fail)} & \multicolumn{2}{c}{Region-wise CP-LLP} & Labels \\
\cmidrule(lr){4-5}\cmidrule(lr){6-7}\cmidrule(lr){8-8}
Degradation & Comp. & Test & CP-LLP & Labels & Worst / fail & Size & Size \\
\midrule
none & indep. & 0.00 & 0.903 / 0.095, 0 & 0.900 / 0.485, 0 & 0.910 / 0, 0 & 0.92 & 0.92 \\
none & corr. & 0.00 & 0.903 / 0.080, 0 & 0.900 / 0.485, 0 & 0.910 / 0, 0 & 0.93 & 0.92 \\
class 0, $s=0.5$ & indep. & 0.00 & 0.902 / 0.145, 0 & 0.900 / 0.495, 0 & 0.910 / 0, 0 & 0.92 & 0.92 \\
class 0, $s=0.5$ & corr. & 0.00 & 0.903 / 0.090, 0 & 0.900 / 0.505, 0 & 0.909 / 0, 0 & 0.93 & 0.92 \\
class 0, $s=1$ & indep. & 0.92 & 0.882 / 1.00, 0.065 & 0.880 / 1.00, 0.24 & 0.905 / 0.070, 0 & 0.92 & 0.92 \\
class 0, $s=1$ & corr. & 0.98 & 0.883 / 1.00, 0.010 & 0.880 / 1.00, 0.20 & 0.903 / 0.120, 0 & 0.92 & 0.92 \\
all, $s=0.5$ & indep. & 0.72 & 0.904 / 0.025, 0 & 0.902 / 0.100, 0 & 0.909 / 0, 0 & 0.92 & 0.92 \\
all, $s=0.5$ & corr. & 0.31 & 0.904 / 0.010, 0 & 0.902 / 0.135, 0 & 0.909 / 0, 0 & 0.93 & 0.92 \\
all, $s=1$ & indep. & 1.00 & 0.872 / 1.00, 1.00 & 0.869 / 1.00, 1.00 & 0.905 / 0.095, 0 & 0.93 & 0.92 \\
all, $s=1$ & corr. & 1.00 & 0.865 / 1.00, 1.00 & 0.870 / 1.00, 1.00 & 0.903 / 0.130, 0 & 0.93 & 0.92 \\
\bottomrule
\end{tabular}
\end{table}

Under strong degradation, pooled calibration undercovers the degraded region even when it uses instance labels, so the failure comes from the heterogeneity, not from using proportions (\cref{tab:regions-real}). Calibrating each region separately removes it. In 2{,}000 calibrations, region-wise CP-LLP never misses by more than the tolerance, and its sets are within $0.01$ labels of region-wise calibration with labels. Its raw failures, up to $13\%$, are again evaluation noise: under strong degradation, region-wise calibration with labels, valid by construction, falls below $0.9$ in $56$--$64\%$ of the repetitions.
The label-free test rejects in $92$--$100\%$ of the repetitions where pooling fails. It also rejects in $31$--$72\%$ of the repetitions under milder degradation of every class, where pooling still works.
The undercoverage is small here because the network is robust to the degradation. In the synthetic study, where the heterogeneity is stronger and correlated with composition, pooled calibration undercovers badly (worst-class coverage down to $0.66$, in both regions for $K=3$), and the test can miss heterogeneity that already breaks pooling (\cref{app:synthetic}).

\section{Discussion and limitations}
\label{sec:discussion}

Under constancy, class-conditional prediction sets can be calibrated without instance labels, provided bag compositions vary enough. The bags then act as $\neff_k$ labeled instances of class $k$, and in the worst case over class distributions no estimator can extract more than this from the same bags, up to constant factors (\cref{thm:lower,thm:lower-fixed}). Whether proportions are enough for a given problem is therefore a question about the design of the bags.

This has a practical consequence. Since $\neff_k$ depends only on bag sizes and proportions, it can be computed before looking at any score. When bags can be chosen, for example by deciding which municipalities to group, the design should maximize the smallest $\neff_k$. In our ten-class benchmarks, sets became informative at a few hundred and came close to labeled calibration at about $800$. Concentrated compositions reached that with $10{,}000$--$20{,}000$ calibration images. Uniformly random compositions, the usual choice in LLP benchmarks, need several times more, because each bag then says little about any single class, and fewer classes reduce the requirement sharply (\cref{fig:neff}(b)).

The guarantee also rests on two assumptions that the bags cannot certify: each class has the same distribution in every bag, and instances are independent given their labels. If the first fails across known groups of bags, calibrating each group separately restores the guarantee, as long as each group has enough variation in composition; the test of \cref{prop:test} detects large differences between groups but can miss small ones.

Coverage at new locations is a harder problem. When we calibrated on some EuroSAT cells and evaluated on others, at least one class fell below target in $73\%$ of the repetitions for CP-LLP and in $74\%$ for labeled PAC calibration (\cref{app:observed-bags}). Labels did not help, so the cause is not aggregation. This split mixes two effects we cannot separate here, dependence among images from the same place and differences in class distributions between places, and a guarantee for new places would need places rather than images as the sampling unit. Finally, we assume that the proportions are the realized counts. Official statistics may not be, and a class that is systematically over-reported biases its estimated coverage curve.

Several questions remain open. On the theoretical side, our lower bounds concern estimation at a fixed threshold; a lower bound on the size of valid sets near $c_k=1-\alpha$ would show how much of the remaining gap to labeled calibration is unavoidable, and the method of bounds \citep{duncan1953alternative} suggests how the guarantee could be extended to bounded heterogeneity. On the empirical side, the method should be tested with aggregates as they occur in practice, specially on those where both constancy and the accuracy of the reported proportions can be examined.

\section*{Use of AI tools}
Large language models helped us explore proof strategies (in particular for \cref{thm:lower-fixed}), draft and review code, and edit the text. We verified every proof step by step, audited the implementation and checked key identities numerically, such as the Krawtchouk expansion and the exact two-point bounds. We take full responsibility for the content.

\appendix
\section{Proofs}
\label{app:proofs}

\Cref{app:tools} collects the probabilistic facts and the two-point method that the later proofs use. \Cref{app:algebra} proves the algebraic results on the fit (\cref{lem:unmix}, \cref{prop:unbiased,prop:neff}), \cref{app:bernstein} \cref{thm:pac} in the two models, \cref{app:lower} the lower bounds, and \cref{app:regions} the results on regions.
Except where the i.i.d.\ model is used, probabilities and expectations are conditional on the labels $Y$.
By \cref{ass:rank}, $G$ is invertible. As in the main text, $\bw_b=G^{-1}\bp_b$, $e_k$ is the $k$-th canonical basis vector, and $\bu^\star=G^{-1}e_k/[G^{-1}]_{kk}$.

\subsection{Tools}
\label{app:tools}

\paragraph{Concentration.}
Let $D_1,\dots,D_n$ be independent with mean zero, $D_i$ in an interval of length $\ell_i$, $|D_i|\le M$, and $\sigma^2=\sum_i\mathrm{Var}(D_i)$. Then for every $\varepsilon>0$
\begin{align}
  \label{eq:hoeffding}
  \P\Bigl(\Bigl|\sum_iD_i\Bigr|\ge\varepsilon\Bigr)&\le2\exp\Bigl(-\frac{2\varepsilon^2}{\sum_i\ell_i^2}\Bigr)
  &&\text{(Hoeffding \citep{hoeffding1963probability})},\\
  \label{eq:bernstein}
  \P\Bigl(\Bigl|\sum_iD_i\Bigr|\ge\varepsilon\Bigr)&\le2\exp\Bigl(-\frac{\varepsilon^2}{2\sigma^2+2M\varepsilon/3}\Bigr)
  &&\text{(Bernstein \citep{boucheron2013concentration})}.
\end{align}
The one-sided versions, for $\P(\sum_iD_i\ge\varepsilon)$, hold without the factor $2$. By \cref{lem:unmix}(ii), every entry $\hat F_{k|j}(t)-F_{k|j}(t)$ of the fit error is such a sum, with one term per instance, $\ell_{bi}=|w_{bj}|$, $\sum_{b,i}\ell_{bi}^2=[G^{-1}]_{jj}$ and $M=\max_b|w_{bj}|$.

\paragraph{Two-point lower bounds.}
We use the following quantities. For two laws $\P_0,\P_1$ of the data, let $\mathrm{TV}=\sup_E|\P_0(E)-\P_1(E)|$ be their total-variation distance, $\mathrm{KL}=\mathrm{KL}(\P_0\,\|\,\P_1)$, $\mathrm{BC}=\int\sqrt{d\P_0\,d\P_1}$ their Bhattacharyya coefficient and, for laws on the integers,
\[
  \chi^2(\P_1\,\|\,\P_0)=\sum_m(\P_1(m)-\P_0(m))^2/\P_0(m).
\]

Both lower bounds use Le Cam's two-point method \citep{lecam1973convergence,yu1997assouad}. If two models with laws $\P_0,\P_1$ of the data have coverages $c^0,c^1$ with $|c^1-c^0|=h$, the events $\{|\hat c-c^0|<h/2\}$ and $\{|\hat c-c^1|<h/2\}$ are disjoint for every estimator $\hat c$, so
\[
  \P_0(|\hat c-c^0|\ge h/2)+\P_1(|\hat c-c^1|\ge h/2)\ge1-\mathrm{TV}
\]
\citep[Sec.~2.2 and the proof of Thm.~2.2(i)]{tsybakov2009introduction}; if $1-\mathrm{TV}\ge2\delta$, one of the two models has $\P_i(|\hat c-c^i|\ge h/2)\ge\delta$. We bound $1-\mathrm{TV}=\int\min(d\P_0,d\P_1)$ from below by the Bretagnolle--Huber inequality, $1-\mathrm{TV}\ge\tfrac12e^{-\mathrm{KL}}$ \citep[Lemma~2.6]{tsybakov2009introduction}, and by Le Cam's inequality, $1-\mathrm{TV}\ge\tfrac12\mathrm{BC}^2$ \citep[Lemma~2.3]{tsybakov2009introduction}. The facts on $\mathrm{BC}$ used in the proof of \cref{thm:lower-fixed}, that it factorizes over independent coordinates and that $1-\mathrm{BC}\le\tfrac12\chi^2$, are in \citet[Sec.~2.4]{tsybakov2009introduction}, whose squared Hellinger distance is $2(1-\mathrm{BC})$.

\subsection{The fit (\cref{lem:unmix}, \cref{prop:unbiased,prop:neff})}
\label{app:algebra}

We use three identities for the weighted design matrix. Since $G=\sum_bN_b\bp_b\bp_b^\top$ and $\bp_b^\top\one=1$,
\begin{equation}
  \label{eq:identities}
  \sum_bN_b\bw_b\bp_b^\top=I,
  \qquad
  \sum_bN_b\bw_b\bw_b^\top=G^{-1},
  \qquad
  \sum_bN_b\bw_b=\one,
\end{equation}
because the first two sums equal $G^{-1}G$ and $G^{-1}GG^{-1}$, and the third is the first applied to $\one$.

\begin{proof}[Proof of \cref{lem:unmix}]
The normal equations of \eqref{eq:unmix} are
\[
  G\bm\theta=\sum_b\bp_bS_{bk}(t),\qquad\text{whose unique solution is}\qquad \Fhat_k(t)=\sum_b\bw_bS_{bk}(t).
\]

(i) By \eqref{eq:mixture} and the first identity in \eqref{eq:identities},
\[
  \E\Fhat_k(t)=\sum_bN_b\bw_b\bp_b^\top\Fvec_k(t)=\Fvec_k(t).
\]
If every score is at most $t$, then $S_{bk}(t)=N_b$ and $\Fhat_k(t)=\one$ by the third identity.

(ii) Since $\E S_{bk}(t)=\sum_iF_{k|Y_{bi}}(t)$, the error
\[
  \chat_k(t)-c_k(t)=\sum_bw_{bk}(S_{bk}(t)-\E S_{bk}(t))\quad\text{equals}\quad \sum_{b,i}w_{bk}\xi_{bi}.
\]
Given $Y$, the $\xi_{bi}$ are independent by \cref{ass:constancy}, have mean zero, lie in an interval of length one and have variance $F_{k|j}(t)(1-F_{k|j}(t))$ for an instance of class $j$. The $(k,k)$ entry of the second identity gives $\sum_bN_bw_{bk}^2=[G^{-1}]_{kk}$, and summing the variances over the $n_{bj}$ instances of each class gives $\sigma_k^2(t)$. The same argument applies to $\hat F_{k|j}(t)$, with $w_{bj}$ in place of $w_{bk}$.

(iii)
\[
  \E\sum_b\lambda_bS_{bk}(t)=\bigl(\sum_bN_b\lambda_b\bp_b\bigr)^\top\Fvec_k(t).
\]
This equals $F_{k|k}(t)$ for every $\Fvec_k(t)\in[0,1]^K$ if and only if $\sum_bN_b\lambda_b\bp_b=e_k$, because $[0,1]^K$ contains $e_1,\dots,e_K$ and hence spans $\R^K$. For such $\bm\lambda$, multiplying by $G^{-1}e_k$ and using the Cauchy--Schwarz inequality and (ii),
\[
  [G^{-1}]_{kk}=\sum_bN_b\lambda_b\,w_{bk}\le\Bigl(\sum_bN_b\lambda_b^2\Bigr)^{1/2}[G^{-1}]_{kk}^{1/2},
\]
so $\sum_bN_b\lambda_b^2\ge[G^{-1}]_{kk}$, with equality if and only if $\lambda_b=w_{bk}$ for every bag. Finally,
\[
  \begin{aligned}
    \mathrm{Var}\sum_b\lambda_bS_{bk}(t)&=\sum_b\lambda_b^2\sum_iF_{k|Y_{bi}}(t)(1-F_{k|Y_{bi}}(t))\\
    &\le\tfrac14\sum_bN_b\lambda_b^2,
  \end{aligned}
\]
with equality when every $F_{k|j}(t)=\tfrac12$.

(iv) By the Cauchy--Schwarz inequality in the inner product defined by $G$,
\[
  1=u_k=(G^{-1}e_k)^\top G\bu\le(e_k^\top G^{-1}e_k)^{1/2}(\bu^\top G\bu)^{1/2},
\]
with equality if and only if $\bu$ is proportional to $G^{-1}e_k$, that is, $\bu=\bu^\star$. Finally,
\[
  \bp_b^\top\bu^\star=\bp_b^\top G^{-1}e_k/[G^{-1}]_{kk}=w_{bk}/[G^{-1}]_{kk}.
\]
Parts (iii) and (iv) are the same Cauchy--Schwarz inequality, read on the weights and on the directions.
\end{proof}

\begin{proof}[Proof of \cref{prop:unbiased}]
If $P$ has full column rank, \cref{lem:unmix}(i) writes $c_k(t)=\sum_bw_{bk}\E S_{bk}(t)$. If $P\bu=0$ with $u_k\neq0$, the profiles $\Fvec_k(t)$ and $\Fvec_k(t)+\lambda\bu$ produce the same expected counts \eqref{eq:mixture} for every $\lambda$; for small $|\lambda|$ both lie in $[0,1]^K$, because $\Fvec_k(t)$ lies in the interior, and their $k$-th entries differ. Both profiles come from actual class laws: with $A=\{x:s(x,k)\le t\}$ and $\Fvec'=\Fvec_k(t)+\lambda\bu$, the measures
\[
  P'_j=\frac{F'_j}{F_{k|j}(t)}P_j(\,\cdot\cap A)+\frac{1-F'_j}{1-F_{k|j}(t)}P_j(\,\cdot\cap A^c)
\]
are probability distributions with $P'_j(A)=F'_j$, well defined because $F_{k|j}(t)\in(0,1)$, a second use of the interior assumption. (At the boundary of $[0,1]^K$ the box constraint can restore identification.)
\end{proof}

\begin{proof}[Proof of \cref{prop:neff}]
(i) With $D=NI$, $G=NP^\top P$.
(ii) With pure bags, $G=\mathrm{diag}(n_1,\dots,n_K)$, where $n_k$ is the number of class-$k$ instances, and $\bw_b=e_j/n_j$ for a bag of class $j$; so \eqref{eq:chat} is the empirical distribution function of the class-$k$ scores and bound (a) is the labeled PAC rule.
(iii) By the law of large numbers,
\[
  G/(NB)=B^{-1}\sum_b\bp_b\bp_b^\top\to\E[\bp\bp^\top]
\]
in probability, where $\bp$ is the proportion vector of one bag, and $\neff_k/(NB)=1/[(G/(NB))^{-1}]_{kk}$. For $\bm\pi\sim\mathrm{Dirichlet}(a\one_K)$,
\[
  \E\pi_j=1/K,\qquad \E\pi_j^2=(a+1)/(K(Ka+1))\quad\text{and}\quad \E\pi_i\pi_j=a/(K(Ka+1))
\]
for $i\neq j$, and multinomial sampling gives
\[
  \E p_j^2=(1-1/N)\E\pi_j^2+\E\pi_j/N\quad\text{and}\quad \E p_ip_j=(1-1/N)\E\pi_i\pi_j.
\]
Hence $\E[\bp\bp^\top]=\gamma I+\alpha J$, where $J$ is the all-ones matrix,
\[
  \alpha=(1-1/N)a/(K(Ka+1))\quad\text{and}\quad \gamma=(1-1/N)/(K(Ka+1))+1/(NK)>0.
\]
Since $\bp^\top\one=1$, $\E[\bp\bp^\top]\one=\E\bp=\one/K$, so $\gamma+K\alpha=1/K$ and $(\gamma I+\alpha J)^{-1}=(I-K\alpha J)/\gamma$, whose diagonal entries are $(1-K\alpha)/\gamma$. Therefore
\[
  \neff_k/(NB)\to\gamma/(1-K\alpha),
\]
and substituting
\[
  \gamma=(N+Ka)/(NK(Ka+1))\quad\text{and}\quad 1-K\alpha=(N(1+(K-1)a)+a)/(N(Ka+1))
\]
gives the stated limit. For $a=1$ it is $(N+K)/(K(NK+1))$, and $\E n_k=NB\,\E\pi_k=NB/K$.
\end{proof}

\subsection{Coverage from proportions (\cref{thm:pac})}
\label{app:bernstein}

\paragraph{Bound (a) in the i.i.d.\ model.}
There $P$ holds the nominal proportions and, unconditionally on the labels, the indicators $\ind\{s(X_{bi},k)\le t\}$ are i.i.d.\ $\mathrm{Ber}(\bp_b^\top\Fvec_k(t))$ within bag $b$ and independent across bags. Hence $\E S_{bk}(t)=N_b\bp_b^\top\Fvec_k(t)$ as in \eqref{eq:mixture}, and \cref{lem:unmix}(i) and the error decomposition of (ii) hold with
\[
  \xi_{bi}=\ind\{s(X_{bi},k)\le t\}-\bp_b^\top\Fvec_k(t),
\]
again independent, centered and in intervals of length one. The proof of (a) uses nothing else, so bound (a) is valid in this model too.

\begin{proof}[Proof of \cref{thm:pac}(b)]
As in the proof of (a), fix $k$, let $t^\circ=t^\circ_k$ be the largest grid point with $c_k(t^\circ)<1-\alpha$ (if there is none, there is nothing to prove), and recall that a threshold with coverage below $1-\alpha$ is returned only if
\[
  \chat_k(t^\circ)-\varepsilon^{\mathrm B}_k(t^\circ)\ge1-\alpha.
\]
We show that this event has probability at most $\delta/K$; a union bound over the $K$ classes then concludes. The point $t^\circ$ is deterministic, so the data dependence of $\varepsilon^{\mathrm B}_k$ only enters through events at this single point.

\emph{Stage 1: confidence intervals for the membership profile.} For each $j$, \eqref{eq:hoeffding} applied to $\hat F_{k|j}(t^\circ)$ gives
\[
  \P(|\hat F_{k|j}(t^\circ)-F_{k|j}(t^\circ)|>\beta_j)\le2e^{-L_1}=\delta_1/K^2.
\]
A union bound over the $K$ entries gives an event $E_1$ with $\P(E_1^c)\le\delta_1/K$ on which $F_{k|j}(t^\circ)\in I_{kj}(t^\circ)$ for every $j$ (since $F_{k|j}(t^\circ)\in[0,1]$, it lies in the projected interval whenever $|\hat F_{k|j}(t^\circ)-F_{k|j}(t^\circ)|\le\beta_j$), and hence $\bar\sigma_k^2(t^\circ)\ge\sigma_k^2(t^\circ)$.

\emph{Stage 2: Bernstein with the true variance.} Let
\[
  \varepsilon_k(\sigma^2)=M_kL_2/3+\sqrt{(M_kL_2/3)^2+2\sigma^2L_2},
\]
the positive root of $\varepsilon^2=2L_2(\sigma^2+M_k\varepsilon/3)$, which is increasing in $\sigma^2$; by definition $\varepsilon^{\mathrm B}_k(t)=\varepsilon_k(\bar\sigma_k^2(t))$. By \cref{lem:unmix}(ii), $\chat_k(t^\circ)-c_k(t^\circ)$ has terms bounded by $M_k$ and variance $\sigma_k^2(t^\circ)$, so the one-sided form of \eqref{eq:bernstein} gives an event $E_2$ with $\P(E_2^c)\le e^{-L_2}=\delta_2/K$ on which
\[
  \chat_k(t^\circ)-c_k(t^\circ)<\varepsilon_k(\sigma_k^2(t^\circ)).
\]

\emph{Combination.} On $E_1\cap E_2$, monotonicity of $\varepsilon_k(\cdot)$ gives
\[
  \chat_k(t^\circ)-\varepsilon^{\mathrm B}_k(t^\circ)\le\chat_k(t^\circ)-\varepsilon_k(\sigma_k^2(t^\circ))<c_k(t^\circ)<1-\alpha,
\]
so $t^\circ$ is not certified; and
\[
  \P(E_1^c\cup E_2^c)\le(\delta_1+\delta_2)/K=\delta/K.
\]
\end{proof}

\begin{remark}
The split $\delta_1=\delta/4$ is used in all experiments. When $\neff_k$ is small and the weights are very uneven, the term $M_kL_2/3$ can make \eqref{eq:eps-bern} larger than the Hoeffding slack; the choice between the two must be made before seeing the calibration data, or both can be used with $\delta$ split between them.
In our simulations the variance-adaptive slack at the returned threshold is smaller than \eqref{eq:eps} by a median of $19\%$ ($K=3$) and $23\%$ ($K=10$), and larger in 8 of the 120 configurations, by up to $11\%$ (\cref{app:synthetic}).
Bound (b) is proved only in the fixed-count model: in the i.i.d.\ model a bag's membership count is binomial, and its variance exceeds $\sum_jn_{bj}F_{k|j}(t)(1-F_{k|j}(t))$ by $N_b$ times the variance of $F_{k|Y}(t)$ over the bag's random labels, which $\bar\sigma_k^2$ need not bound (and the realized counts in $m_{kj}$ are not observed there).
\end{remark}

\subsection{Lower bounds (\cref{thm:lower,thm:lower-fixed})}
\label{app:lower}

Throughout this subsection $L=\log(1/(4\delta))$, $u=\bu^\star$, with entries $u_j$, and $(Pu)_b=\bp_b^\top u$. By \cref{lem:unmix}(iv),
\[
  u_k=1\qquad\text{and}\qquad \sum_bN_b(Pu)_b^2=u^\top Gu=\neff_k;
\] since the rows of $P$ lie in the simplex, $|(Pu)_b|\le\lVert u\rVert_\infty$.

\paragraph{A two-point family.}
Let $A=\{x:s(x,k)\le t\}$, fix distributions $R_1$ on $A$ and $R_0$ on $A^c$, and for $\theta\in[0,1]^K$ let $P^\theta_j=\theta_jR_1+(1-\theta_j)R_0$. Then $P^\theta_j(A)=\theta_j$, so the membership profile is $\Fvec_k(t)=\theta$ and the coverage is $c_k(t)=\theta_k$. Both proofs compare $\theta^0=\tfrac12\one$ with $\theta^1=\tfrac12\one+hu$, whose coverages differ by $hu_k=h$, and both reduce the data to the indicators $Z_{bi}=\ind\{X_{bi}\in A\}$: given the indicators, each instance has law $R_{Z_{bi}}$, which does not depend on $\theta$.

\begin{proof}[Proof of \cref{thm:lower}]
In the i.i.d.\ model the instances of bag $b$ are i.i.d.\ from $\sum_jp_{bj}P^\theta_j=q_bR_1+(1-q_b)R_0$ with $q=P\theta$, so the likelihood ratio of the two models depends on the data only through the indicators ($R_0$ and $R_1$ have disjoint supports, so $Z_{bi}$ is a function of $X_{bi}$, and by the chain rule the divergence between the laws of an instance equals that between the laws of its indicator), which are i.i.d.\ $\mathrm{Ber}(q_b)$ within bag $b$ and independent across bags. Hence
\[
  \mathrm{KL}=\sum_bN_b\,\mathrm{KL}(\mathrm{Ber}(q^0_b)\,\|\,\mathrm{Ber}(q^1_b)),
\]
with $q^0_b=\tfrac12$ and $q^1_b=\tfrac12+h(Pu)_b$.
Take $h=\sqrt{3L/(8\neff_k)}$. The condition $\neff_k\ge6L\lVert u\rVert_\infty^2$ gives $h\lVert u\rVert_\infty\le\tfrac14$, so $\theta^1\in[\tfrac14,\tfrac34]^K$ and $|q^1_b-\tfrac12|\le\tfrac14$. For $|x|\le\tfrac14$,
\[
  \mathrm{KL}(\mathrm{Ber}(\tfrac12)\,\|\,\mathrm{Ber}(\tfrac12+x))=-\tfrac12\log(1-4x^2)\le\tfrac83x^2,
\]
so
\[
  \mathrm{KL}\le\tfrac83h^2\sum_bN_b(Pu)_b^2=\tfrac83h^2\,\neff_k=L.
\]
By the Bretagnolle--Huber inequality, $1-\mathrm{TV}\ge\tfrac12e^{-L}=2\delta$, and by the two-point method one of the two models has $\P(|\hat c-c_k(t)|\ge h/2)\ge\delta$ with $h/2=\sqrt{3L/(32\neff_k)}$.
\end{proof}

\begin{remark}[Interpretation of the lower bound]
For a single class, the slack of bound (a),
\[
  \sqrt{\log(1/\delta)/(2\neff_k)},
\]
has the same rate in $\neff_k$ as the lower bound. Their ratio is about $3.2$ at $\delta=0.05$ and $3.7$ at $\delta=0.1$ and grows as $\delta\to1/4$; the union over classes adds the $\log K$ term (ratio $5.2$ for $K=10$ at $\delta=0.1$). No estimator improves the $1/\sqrt{\neff_k}$ rate in the worst case; only a better design $P$ does. The bound is a worst case over $P_1,\dots,P_K$ at a fixed threshold, attained near $c_k(t)=\tfrac12$; it is not a lower bound on the size of the sets returned by a valid threshold rule near $c_k=1-\alpha$, where a local analysis could give a different dependence on $\alpha$.
The condition $\neff_k\ge6L\lVert u\rVert_\infty^2$ only excludes very small samples: by Cauchy--Schwarz,
\[
  |u_j|\le\sqrt{[G^{-1}]_{jj}/[G^{-1}]_{kk}}=\sqrt{\neff_k/\neff_j},
\]
so it holds whenever $\min_j\neff_j\ge6L$, about $5.5$ at $\delta=0.1$. The supremum may be taken over any class of laws $P_1,\dots,P_K$ that contains the two-point mixtures of the proof, for instance laws with densities when $\{x:s(x,k)\le t\}$ and its complement have positive Lebesgue measure.
\end{remark}

\paragraph{Fixed counts.}
When the realized counts are known, a bag's membership count is a sum of independent indicators with success probabilities $\theta_{Y_{bi}}$, a Poisson-binomial law, rather than a binomial with the average success probability. This reduces its variance and is the extra information of the fixed-count model. The next theorem shows that it enters only at order $h^4$, against $h^2$ for the bag means. For bag $b$ let
\begin{equation*}
  \omega_b=\max\bigl\{|u_j-(Pu)_b|:\,n_{bj}>0\bigr\}
\end{equation*}
measure how heterogeneous the bag is in the direction $u$; $\omega_b=0$ for pure bags.

\begin{theorem}[Minimax lower bound, fixed counts]
\label{thm:lower-fixed}
Under \cref{ass:constancy,ass:rank}, with bags observed as unordered sets and their realized counts known, fix $k$, $t$, $\delta$ and $L$ as in \cref{thm:lower}, let $u=\bu^\star$, and assume
\begin{equation}
  \label{eq:lb-cond}
  \begin{aligned}
    \text{(C1) }&\neff_k\ge48L\lVert u\rVert_\infty^2,\\[2pt]
    \text{(C2) }&(\neff_k)^2\ge132\,L\sum_{b=1}^B\omega_b^4,\\[2pt]
    \text{(C3) }&\max_bN_b(Pu)_b^2\le\neff_k/L.
  \end{aligned}
\end{equation}
Then every estimator $\hat c$ computed from the bags and their counts satisfies
\begin{equation*}
  \sup_{P_1,\dots,P_K}\P\Bigl(|\hat c-c_k(t)|\ge(64\sqrt2)^{-1/2}\sqrt{L/\neff_k}\Bigm|Y\Bigr)\ge\delta.
\end{equation*}
\end{theorem}

The proof uses the observation that the counts add to the information of the bag means, of order $h^2\neff_k$, a term of order $h^4\sum_b\omega_b^4$ from within-bag heterogeneity, which (C2) keeps small in comparison. Observing bags as unordered sets means that they are exchangeable; an order related to the labels, such as a spatial one, would carry more information. The proof needs one estimate on Poisson-binomial laws: centering the success probabilities removes the first-order difference from the binomial, and what remains is of fourth order.

\begin{lemma}[Poisson-binomial against binomial]
\label{lem:pbin}
Let $Q=\mathrm{Bin}(N,p)$ with $p\in(0,1)$, and let $Q'$ be the law of a sum of $N$ independent indicators with success probabilities $p+z_i\in[0,1]$, where $\sum_iz_i=0$, so that $p$ is their average. Let $\kappa=1/(p(1-p))$, $\bar z=\max_i|z_i|$ and $\rho=4\mathrm e\kappa\bar z^2$, where $\mathrm e$ is Euler's number. If $\rho\le\tfrac12$, then
\[
  \chi^2(Q'\,\|\,Q)\le\tfrac52\rho^2=40\mathrm e^2\kappa^2\bar z^4.
\]
\end{lemma}

The condition $\rho\le\tfrac12$ does not imply $p+z_i\in[0,1]$ when $p<1/(1+8\mathrm e)\approx0.044$ or $p>8\mathrm e/(1+8\mathrm e)$; in the proof of \cref{thm:lower-fixed} all success probabilities lie in $[\tfrac14,\tfrac34]$.

\begin{proof}
Let $\mathsf e_r$ be the $r$-th elementary symmetric polynomial. For $x\in\{0,1\}^N$ and $y_i=\kappa(x_i-p)$, the likelihood ratio of the two product laws of the indicators is
\[
  \prod_i(1+z_iy_i)=\sum_{S\subseteq[N]}\prod_{i\in S}z_iy_i.
\]
Under the product law of $Q$, given $m=\sum_ix_i$ every arrangement is equally likely, so $Q'(m)/Q(m)$ is the conditional expectation of this ratio given $m$. The polynomial $K_r=\mathsf e_r(x_1-p,\dots,x_N-p)$ is symmetric in binary arguments, hence a function of $m$, and by exchangeability
\[
  \E[\prod_{i\in S}(x_i-p)\mid m]=K_r(m)/\binom Nr
\]
whenever $|S|=r$. Therefore
\[
  \frac{Q'(m)}{Q(m)}=\sum_{r=0}^N\frac{\mathsf e_r(z)\,\kappa^r}{\binom Nr}\,K_r(m).
\]
The products $\prod_{i\in S}(x_i-p)$ are centered, uncorrelated for distinct $S$ and have variance $\kappa^{-|S|}$, so the $K_r$, the Krawtchouk polynomials of \citet{roos2001krawtchouk}, are orthogonal under $Q$ with $\E_QK_r^2=\binom Nr\kappa^{-r}$. Since $K_0=1$,
\[
  \chi^2(Q'\,\|\,Q)=\E_Q\Bigl(\frac{Q'}{Q}-1\Bigr)^2=\sum_{r=1}^N\frac{\mathsf e_r(z)^2\,\kappa^r}{\binom Nr},
\]
and the $r=1$ term vanishes because $\mathsf e_1(z)=\sum_iz_i=0$.
If $\bar z=0$, then $Q'=Q$; assume $\bar z>0$. To bound $\mathsf e_r(z)$, the coefficient of $y^r$ in $\prod_i(1+z_iy)$, let $\Lambda=\sum_iz_i^2$. For complex $|y|\le1/(2\bar z)$, every $|z_iy|\le\tfrac12$, and the series of the principal logarithms, whose first-order term $y\sum_iz_i$ vanishes, gives
\[
  \begin{aligned}
    \Bigl|\sum_i\log(1+z_iy)\Bigr|&=\Bigl|\sum_{l\ge2}\frac{(-1)^{l-1}y^l}l\sum_iz_i^l\Bigr|\\
    &\le\Lambda|y|^2\sum_{l\ge2}\frac{(\bar z|y|)^{l-2}}l\le\Lambda|y|^2,
  \end{aligned}
\]
hence $|\prod_i(1+z_iy)|\le\exp(\Lambda|y|^2)$, and Cauchy's estimate on the circle of radius $R\le1/(2\bar z)$ gives
\[
  |\mathsf e_r(z)|\le R^{-r}\exp(\Lambda R^2).
\]
With $\binom Nr\ge(N/r)^r$, the $r$-th term is at most $(\kappa r/(NR^2))^r\exp(2\Lambda R^2)$. If $r\le\Lambda/(2\bar z^2)$, the radius $R^2=r/(2\Lambda)$ is admissible and the term is at most $\rho'^r$ with $\rho'=2\mathrm e\kappa\Lambda/N\le\rho/2$, because $\Lambda\le N\bar z^2$. Otherwise take $R=1/(2\bar z)$: then $2\Lambda R^2=\Lambda/(2\bar z^2)<r$ and $r\le N$, so the term is at most $(4\mathrm e\kappa\bar z^2)^r=\rho^r$. Summing over $r\ge2$ (the $r=1$ term vanishes) the two geometric series with ratios $\rho',\rho\le\tfrac12$,
\[
  \chi^2(Q'\,\|\,Q)\le2(\rho'^2+\rho^2)\le\tfrac52\rho^2.
\]
\end{proof}

\begin{proof}[Proof of \cref{thm:lower-fixed}]
\emph{Reduction.} Given $Y$, the indicators $Z_{bi}$ are independent $\mathrm{Ber}(\theta_{Y_{bi}})$. A bag observed as an unordered set is, given $S_b=\sum_iZ_{bi}$, a multiset of $S_b$ draws from $R_1$ and $N_b-S_b$ draws from $R_0$, whose law does not depend on $\theta$; so the bag counts $S_b$ are sufficient, and they are independent across bags. Under $\theta^0$, $S_b\sim\mu^0_b=\mathrm{Bin}(N_b,\tfrac12)$; under $\theta^1$, $S_b\sim\mu^1_b$, the Poisson-binomial law with success probabilities $\tfrac12+hu_{Y_{bi}}$. Let $Q_b=\mathrm{Bin}(N_b,\bar q_b)$ with $\bar q_b=\tfrac12+h(Pu)_b$, the law that the bag count would have in the i.i.d.\ model.

\emph{Hellinger triangle.} Let $d_H^2=1-\mathrm{BC}$, a squared metric, and $\eta_b=d_H^2(\mu^0_b,\mu^1_b)$, so that $\mathrm{BC}=\prod_b(1-\eta_b)$. Passing through $Q_b$,
\[
  \begin{aligned}
    \eta_b&\le2d_H^2(\mu^0_b,Q_b)+2d_H^2(Q_b,\mu^1_b)\\
    &\le2\sqrt2\,N_bh^2(Pu)_b^2+\chi^2(\mu^1_b\,\|\,Q_b),
  \end{aligned}
\]
using $1-\mathrm{BC}(\mathrm{Ber}(\tfrac12),\mathrm{Ber}(\tfrac12+x))\le\sqrt2x^2$ for $|x|\le\tfrac14$, $1-(1-y)^N\le Ny$ and $d_H^2\le\tfrac12\chi^2$. The first term is the information of the i.i.d.\ model; the second is the extra information of the counts, to which \cref{lem:pbin} applies with $N=N_b$, $Q=Q_b$, $Q'=\mu^1_b$, $p=\bar q_b$, $\kappa=\kappa_b=1/(\bar q_b(1-\bar q_b))$, $z_i=h(u_{Y_{bi}}-(Pu)_b)$, which sum to zero because the proportions are the realized ones, and $\bar z=h\omega_b$.

\emph{Choice of $h$.} Take $h^2=L/(16\sqrt2\,\neff_k)$. Condition (C1) gives $h\lVert u\rVert_\infty\le\tfrac14$, so every success probability lies in $[\tfrac14,\tfrac34]$ and $\kappa_b\le16/3$; with $\omega_b\le2\lVert u\rVert_\infty$ it also gives $L\omega_b^2/\neff_k\le\tfrac1{12}$, hence $\rho_b=4\mathrm e\kappa_bh^2\omega_b^2\le0.214$, and \cref{lem:pbin} gives
\[
  \chi^2(\mu^1_b\,\|\,Q_b)\le\tfrac52\rho_b^2=40\mathrm e^2\kappa_b^2h^4\omega_b^4.
\]
Summing over bags,
\[
  \begin{aligned}
    \sum_b\eta_b&\le2\sqrt2\,h^2\neff_k+16.5\,\frac{L^2}{(\neff_k)^2}\sum_b\omega_b^4\\
    &\le\frac L8+\frac L8=\frac L4,
  \end{aligned}
\]
by (C2). Condition (C3) and $\rho_b\le0.214$ give $\eta_b\le\tfrac18+\tfrac52(0.214)^2<\tfrac18+0.12<\tfrac12$ for every bag, so $\log(1-\eta_b)\ge-2\eta_b$ and
\[
  \tfrac12\mathrm{BC}^2\ge\tfrac12e^{-4\sum_b\eta_b}\ge\tfrac12e^{-L}=2\delta.
\]
Le Cam's inequality and the two-point method conclude, with $h/2=(L/(64\sqrt2\,\neff_k))^{1/2}$.
\end{proof}

\begin{remark}[The conditions]
As for \cref{thm:lower}, (C1) holds whenever $\min_j\neff_j\ge48L$. Pure bags have $\omega_b=0$, so (C2) holds trivially and the fixed-count and i.i.d.\ models coincide. For mixed bags, (C2) asks that the information carried by within-bag heterogeneity, of order $h^4\sum_b\omega_b^4$, be small compared with the information in bag means, of order $h^2\neff_k$. Since $\sum_b\omega_b^4\lesssim B$ while $\neff_k$ grows like $NB$ divided by a factor that depends on $K$ and on the concentration of the compositions, (C2) holds once $BN^2$ is large enough; the constants are not small. At $\delta=0.1$ the three conditions hold for every class in all balanced Dirichlet designs we checked whose mean $\neff_k$ exceeds about $300$, including designs of the same sizes as those with informative sets in \cref{sec:experiments} (we did not check the realized proportion matrices of each repetition); they can fail for some classes in designs with $\neff_k$ below about $300$, where calibration returns near-trivial sets. Condition (C3) excludes a single bag carrying a fraction $1/L$ of the information and is vacuous when $L\le1$. The constants are not optimized: in exact computations of the two-point bound with Poisson-binomial laws at $\delta=0.05$, including designs where the conditions fail, $\tfrac12\mathrm{BC}^2\approx0.47$ when the theorem only needs $2\delta=0.1$, so the conclusion holds there as well and the radius is conservative.
\end{remark}

\subsection{Regions (\cref{prop:pooled,cor:regional,prop:test})}
\label{app:regions}

\begin{proof}[Proof of \cref{prop:pooled}]
For a bag $b$ of region $r$, $\E S_{bk}(t)=N_b\bp_b^\top\Fvec^{(r)}_k(t)$. Summing \eqref{eq:unmix} region by region,
\[
  \begin{aligned}
    \E\Fhat_k(t)&=\sum_rG^{-1}\bigl(\sum_{b\in r}N_b\bp_b\bp_b^\top\bigr)\Fvec^{(r)}_k(t)\\
    &=\sum_rG^{-1}G_r\Fvec^{(r)}_k(t),
  \end{aligned}
\]
and $\sum_rG^{-1}G_r=G^{-1}G=I$. Even the diagonal entries of $A^{(r)}$ need not lie in $[0,1]$, so the pooled estimate can lie outside the range of the regional coverages in either direction.
\end{proof}

\begin{proof}[Proof of \cref{cor:regional}]
Apply \cref{thm:pac} (bound (a) or (b)) in each region at level $\delta/R$ and take a union bound over regions. If a class is absent from every bag of a region, the corresponding column of $P_r$ is zero; dropping it keeps \eqref{eq:mixture} exact in that region, and the corollary applies to the remaining classes whenever the reduced $P_r$ has full column rank.
\end{proof}

\begin{proof}[Proof of \cref{prop:test}]
Within region $r$, \cref{lem:unmix}(ii) applies with weights $G_r^{-1}\bp_b$, and \eqref{eq:hoeffding} with a union bound over the $RK^2T$ quadruples $(r,j,k,t)$ shows that, with probability at least $1-\delta$, every interval $\hat F^{(r)}_{k|j}(t)\pm\beta^{(r)}_j$ contains $F^{(r)}_{k|j}(t)$. Under $H_0$ the true values coincide across regions, so no two intervals are disjoint on that event.
\end{proof}

\section{Synthetic study}
\label{app:synthetic}

\paragraph{Setup.}
Three Gaussian classes in $\R^2$ have means $(0,0)$, $(1.5,0)$, $(0,1.5)$ and identity covariance. A fixed softmax classifier, deliberately overconfident (temperature $0.5$), gives the scores $s(x,k)=1-\hat\pi_k(x)$.
Bag compositions are drawn from $\mathrm{Dirichlet}(\bm1_3)$, labels are sampled from them, and calibration sees only the realized proportions.
We use $\alpha=\delta=0.1$, a uniform grid of $201$ thresholds on $[0,1]$ and $200$ repetitions, and compute true coverages from $4\times10^5$ fresh labeled draws.

\paragraph{Methods.}
\textbf{CP-LLP} is \cref{alg:cpllp}.
The \textbf{labeled PAC oracle} applies the same rule to the instance labels, that is, to the empirical distribution function of each class with the Hoeffding slack. It is not available in our setting and shows what aggregation costs.
\textbf{Pseudo-label} calibration is as in \cref{sec:protocol}.

\begin{table}[t]
\centering
\caption{Synthetic study, $\alpha=\delta=0.1$, 200 repetitions. ``Fail'' is the fraction of repetitions in which some class has true coverage below $0.9$; the guarantee requires it to be at most $\delta=0.1$. Set size is measured on fresh data. Both PAC methods use the Hoeffding slack here.}
\label{tab:toy}
\begin{tabular}{llcccc}
\toprule
Bags & Method & Worst-class coverage & Fail & Set size & $\varepsilon$ \\
\midrule
\multirow{3}{*}{$B=80$, $N=300$}
 & Pseudo-label & 0.788 & 1.000 & 1.31 & --- \\
 & CP-LLP (ours) & 0.921 & 0.000 & 1.87 & 0.026 \\
 & Labeled PAC oracle & 0.913 & 0.000 & 1.80 & 0.015 \\
\midrule
\multirow{3}{*}{$B=300$, $N=300$}
 & Pseudo-label & 0.788 & 1.000 & 1.31 & --- \\
 & CP-LLP (ours) & 0.911 & 0.005 & 1.79 & 0.013 \\
 & Labeled PAC oracle & 0.907 & 0.000 & 1.76 & 0.008 \\
\bottomrule
\end{tabular}
\end{table}

\paragraph{Results.}
The synthetic results are summarized in \cref{tab:toy}.
Pseudo-label calibration fails in every repetition: the model's own posteriors overstate its accuracy, so its sets are too small and the worst class is covered only $79\%$ of the time.
CP-LLP fails in at most one repetition of 200, well below $\delta$, with sets only slightly larger than those of the labeled oracle.
The ratio of the slacks, $0.026/0.015\approx1.7\approx\sqrt3$, matches the factor $K=3$ in effective sample size predicted by \cref{prop:neff}.

\paragraph{Sweep over designs.}
We extend the example to $K\in\{3,10\}$ Gaussian classes. For $K=10$ the classes have unit covariance and means on a circle, with neighboring means $1.5$ apart, and the classifier is the same temperature-$0.5$ softmax. We vary the number of bags $B\in\{30,60,120,300,1000\}$, the bag size $N\in\{50,200,1000\}$ and the Dirichlet concentration $a\in\{0.1,0.3,1,3\}$ of the compositions, for 120 configurations with 200 repetitions each and $\alpha=\delta=0.1$.

\begin{figure}[t]
  \centering
  \includegraphics[width=0.85\linewidth]{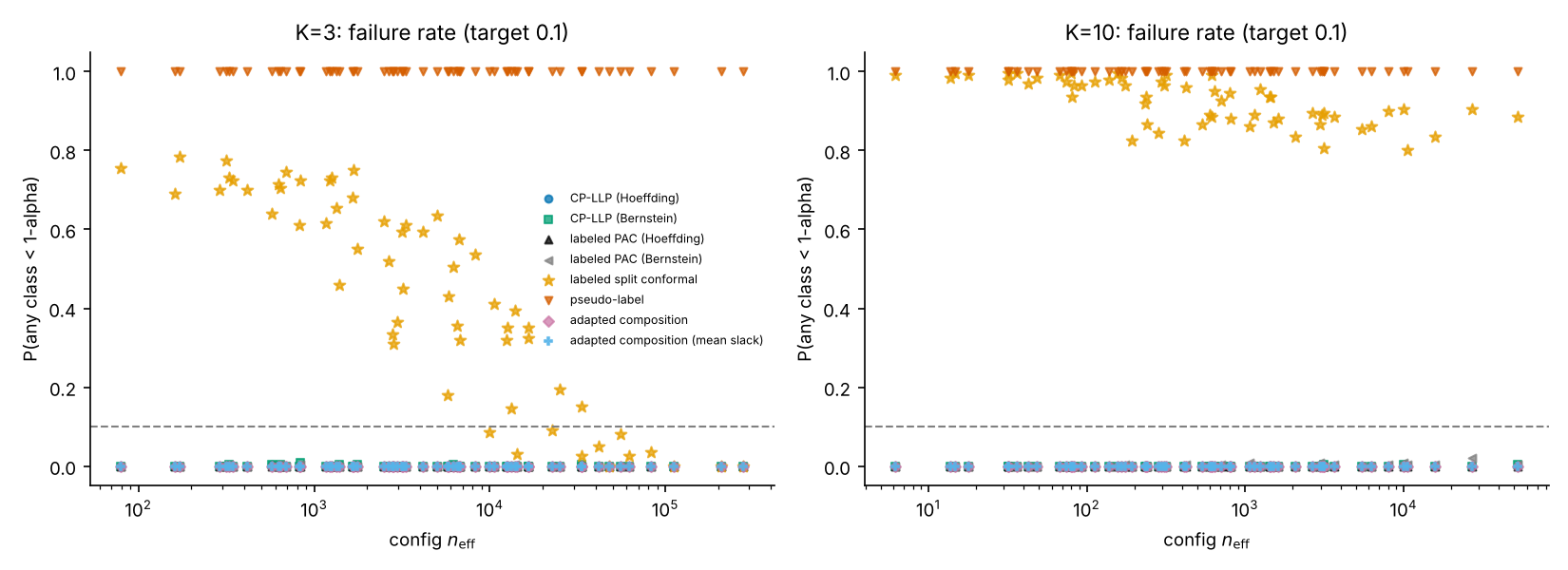}
  \caption{Failure rate, i.e.\ the fraction of repetitions in which some class has true coverage below $1-\alpha$, for every configuration. PAC methods must stay below $\delta=0.1$ (dashed).}
  \label{fig:failure}
\end{figure}

Every method with a PAC guarantee stays far below $\delta$ in every configuration: the largest failure rate is $1\%$ for CP-LLP ($0.5\%$ with the Hoeffding slack) and $2\%$ for the labeled oracles (\cref{fig:failure}). The adapted composition baseline, whose guarantee is of another kind (\cref{app:composition}), does not fail either, mostly because its sets are trivial.
Split conformal with labels, whose guarantee holds on average over calibration sets rather than with high probability, behaves differently: in 108 of the 120 configurations it leaves some class below $0.9$ in more than $10\%$ of the repetitions, while its average per-class coverage stays at or above $0.90$, as promised. This is the difference a PAC guarantee makes.
Pseudo-label calibration fails in every repetition of every configuration, with mean worst-class coverage between $0.74$ and $0.87$.

Under $\mathrm{Dirichlet}(\bm 1_K)$ compositions, \cref{prop:neff} predicts that the slack of CP-LLP exceeds that of the labeled oracle by the factor $\sqrt{(NK+1)/(N+K)}$: $1.72$ for $K=3$ and $3.09$ for $K=10$ when $N=200$, and $\sqrt K$ as $N\to\infty$. In a separate run with $N=200$ and $B$ between $3{,}000$ and $10{,}000$ we measured $1.72$--$1.74$ and $3.09$--$3.25$; in the smaller designs of the sweep the ratio ranges over $1.69$--$1.81$ and $2.90$--$3.83$.
At the returned threshold, the variance-adaptive slack of \cref{thm:pac}(b) is smaller than the Hoeffding slack by a median of $19\%$ ($K=3$) and $23\%$ ($K=10$); in 8 of the 120 configurations it is larger, by up to $11\%$.

The adapted composition baseline returns trivial thresholds ($\hat\tau_k=+\infty$) for at least half of the classes in 59 of the 60 configurations with $K=10$ and in 28 of the 60 with $K=3$. It is informative mainly for $K=3$, with concentrated compositions or with large $N$ and $B$.
CP-LLP sets become informative once $\neff_k$ passes a few hundred, as \cref{sec:aggregation} anticipates, and then approach the size of the labeled oracle's.

\begin{figure}[t]
  \centering
  \includegraphics[width=\linewidth]{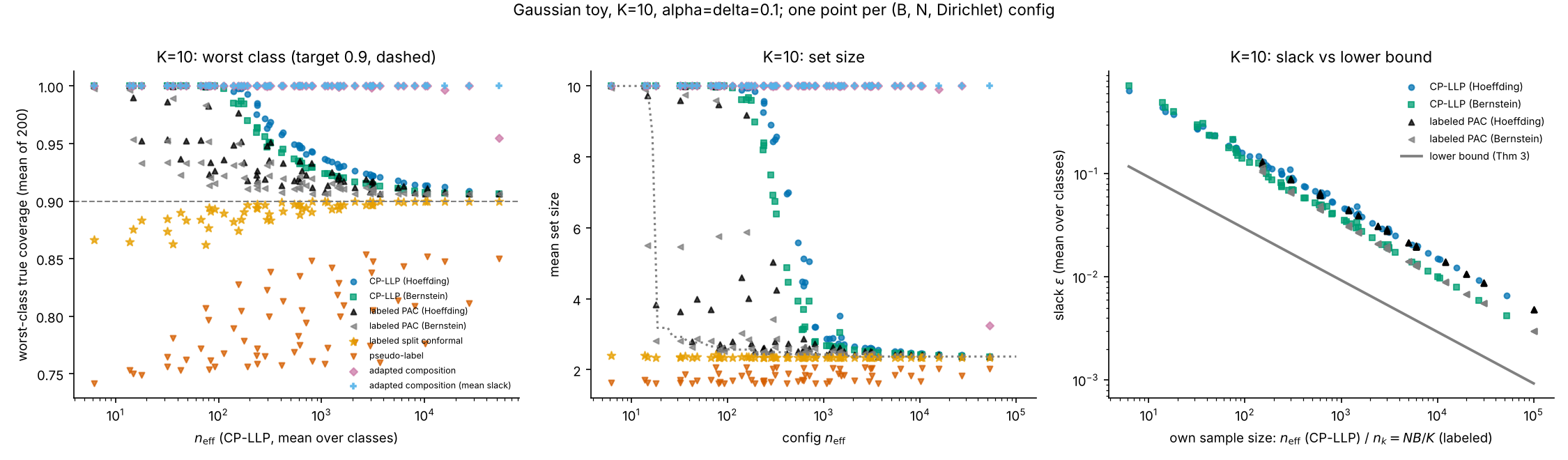}
  \caption{Sweep with $K=10$, $\alpha=\delta=0.1$; one point per configuration $(B,N,\text{concentration})$, 200 repetitions each. Left: mean worst-class true coverage. Middle: mean set size. Right: slack against each method's own sample size, with the lower bound of \cref{thm:lower}. The dotted curve in the middle panel is a heuristic reference (the set size of the population rule whose slack equals the lower bound), not a theorem.}
  \label{fig:sweep}
\end{figure}

\paragraph{Set size with aggregate and instance labels.}
Once the sets are informative, CP-LLP is close to calibration with labels.
For $K=10$, $B=1000$, $N=200$ and $\mathrm{Dirichlet}(\bm1)$ compositions, the mean set sizes are $2.55$ for CP-LLP (Bernstein), $2.40$ for the labeled oracle with the same slack and $2.34$ for split conformal with labels; for $K=3$, $B=300$, $N=200$ they are $1.80$, $1.76$ and $1.73$.
In these two designs the PAC guarantee itself costs $0.03$--$0.06$ labels over split conformal, and the absence of labels adds $0.04$--$0.15$.
When each method is plotted against its own sample size ($\neff_k$ for CP-LLP, the class count for the oracles), CP-LLP and the oracles fall on the same curve (\cref{fig:sweep}, right). The curve lies above the lower bound of \cref{thm:lower} by a factor of about $3.6$--$4.0$ for CP-LLP and $2.9$--$3.5$ for the labeled oracle with the variance-adaptive slack, and $4.5$--$5.2$ with Hoeffding's. For Hoeffding, about $1.2$--$1.4$ of this factor is the union over the $K$ classes, which the single-class lower bound does not pay, and about $3.7$ is the pointwise constant ($\log(1/\delta)$ against $\log(1/(4\delta))$ at $\delta=0.1$). Either way, $\neff_k$ is the exchange rate between aggregate and labeled calibration data.

\begin{figure}[t]
  \centering
  \includegraphics[width=0.85\linewidth]{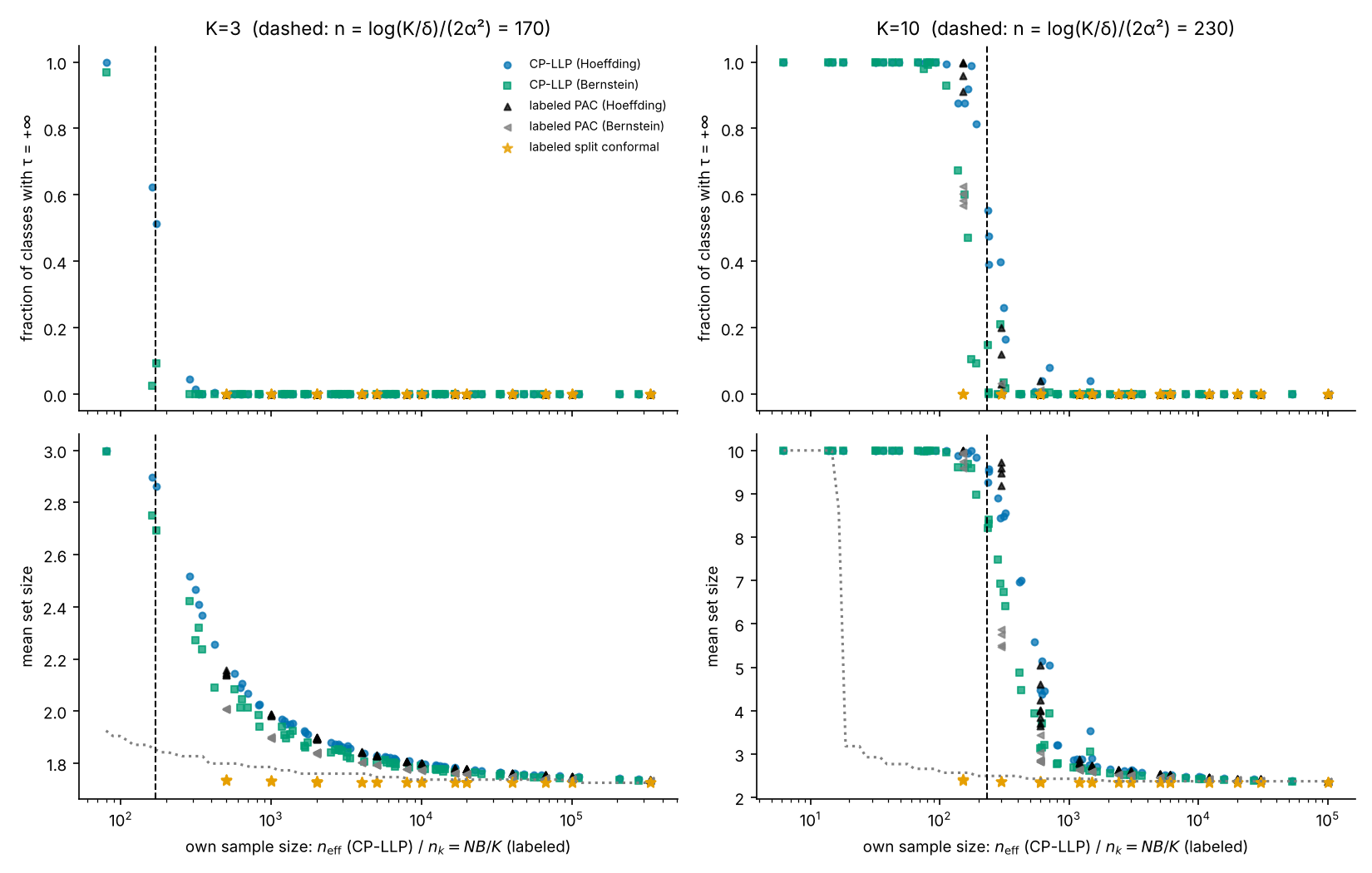}
  \caption{Phase transition. Top: fraction of classes with $\hat\tau_k=+\infty$ (all labels included). Bottom: mean set size. Horizontal axis: $\neff_k$ for CP-LLP and the class count for the labeled oracles. Dashed: $\log(K/\delta)/(2\alpha^2)$. Dotted: heuristic reference, the set size of the population rule whose slack equals the lower bound of \cref{thm:lower}.}
  \label{fig:transition}
\end{figure}

\paragraph{Phase transition.}
\Cref{fig:transition} plots, against each method's own sample size, the fraction of classes that receive a trivial threshold and the mean set size.
For CP-LLP and the PAC oracles alike, the sets switch from trivial to informative near $\neff_k\approx\log(K/\delta)/(2\alpha^2)$ (dashed: $170$ for $K=3$, $230$ for $K=10$), slightly earlier with the variance-adaptive slack, and their size then falls to that of the labeled sets within about a decade.
A few configurations stay partially trivial beyond the line: 12 with the Hoeffding slack and 8 with the variance-adaptive one have, on average, more than $0.05$ trivial classes per repetition (for example $K=10$, $B=30$, $N=1000$, $\mathrm{Dirichlet}(0.1\cdot\bm1)$, with mean $\neff_k\approx1{,}460$). The axis shows the mean over classes, but the class with the smallest $\neff_k$ decides.

\paragraph{Joint versus grouped unmixing.}
Grouping the bags into sets of $K$ and inverting each $K\times K$ system, as in the reduction of \citet{zhang2022llpfc}, is far less efficient than the joint fit.
In a small early experiment (one threshold, unweighted least squares, $K=3$), the root-mean-squared error of the coverage estimate was $0.007$ for the joint fit against $0.017$ for the grouped one (median over groups) with $B=60$, $N=500$, and $0.005$ against $0.012$ with $B=300$, $N=200$. The mean over groups is unstable, because some groups are nearly singular.

\paragraph{Regional heterogeneity.}
We test \cref{sec:regions} on synthetic data with two regions of $B=300$ bags each. In the second region, the mean of class $0$ is moved away from the other classes by $s$ times the distance between classes, so the fixed classifier sees class $0$ differently there.
In the independent design, compositions are $\mathrm{Dirichlet}(\bm1)$ in both regions. In the correlated design they are $\mathrm{Dirichlet}(4,1,\dots,1)$ in the second region, so class $0$ is both more frequent and different there, like a crop that dominates a biome and looks different in it.
We compare pooled calibration, region-wise calibration (\cref{cor:regional}, $\delta/2$ per region) and region-wise labeled PAC calibration, all with the variance-adaptive slack, over 200 repetitions.

\begin{table}[t]
\centering
\caption{Regional heterogeneity, $\alpha=\delta=0.1$. Shift: type and size $s$ of the heterogeneity. Test: rejection rate of the label-free test of \cref{prop:test}. Worst: mean over repetitions of the smallest coverage over classes and regions. Fail: fraction of repetitions with some class below $0.9$ in some region. Size: mean set size over both regions.}
\label{tab:regions}
\footnotesize\setlength{\tabcolsep}{3.5pt}
\begin{tabular}{llccccccccc}
\toprule
& & & \multicolumn{3}{c}{Pooled} & \multicolumn{3}{c}{Region-wise (ours)} & Labels \\
\cmidrule(lr){4-6}\cmidrule(lr){7-9}\cmidrule(lr){10-10}
Design & Shift & Test & Worst & Fail & Size & Worst & Fail & Size & Size \\
\midrule
$K=3$, $N=300$ & none & 0.00 & 0.907 & 0.01 & 1.76 & 0.910 & 0.00 & 1.79 & 1.75 \\
 & indep., 0.5 & 1.00 & 0.863 & 1.00 & 1.64 & 0.910 & 0.00 & 1.65 & 1.61 \\
 & corr., 0.2 & 1.00 & 0.869 & 1.00 & 1.65 & 0.910 & 0.00 & 1.76 & 1.70 \\
 & corr., 1.0 & 1.00 & 0.664 & 1.00 & 1.28 & 0.908 & 0.01 & 1.55 & 1.51 \\
\midrule
$K=10$, $N=1000$ & none & 0.00 & 0.910 & 0.00 & 2.45 & 0.916 & 0.00 & 2.53 & 2.39 \\
 & indep., 0.5 & 1.00 & 0.889 & 0.91 & 2.42 & 0.915 & 0.00 & 2.49 & 2.35 \\
 & corr., 0.2 & 0.27 & 0.884 & 1.00 & 2.42 & 0.914 & 0.00 & 2.54 & 2.37 \\
 & corr., 1.0 & 1.00 & 0.763 & 1.00 & 2.34 & 0.912 & 0.00 & 2.50 & 2.34 \\
\bottomrule
\end{tabular}
\end{table}

We examine the effect of regional heterogeneity in \cref{tab:regions}.
First, pooling fails once the heterogeneity is moderate: with $K=10$ and $N=1000$, a shift of $0.2$ independent of composition already breaks it in $41\%$ of the repetitions. When the heterogeneity is correlated with composition, pooling undercovers badly (worst-class coverage $0.66$ for $K=3$ and $0.76$ for $K=10$), as \cref{prop:pooled} predicts: the pooled estimate is not an average of regional coverages.
Second, region-wise calibration fails in at most $1\%$ of the repetitions. When each region has a large effective sample ($K=3$, and $K=10$ with $N=1000$), its sets are within $0.04$--$0.17$ labels of region-wise calibration with instance labels; pooled sets are smaller only because they are wrong. With smaller regional samples the cost grows: with $K=10$ and $N=300$, region-wise sets have $2.7$--$3.2$ labels against $2.4$ with labels. This is the price of \cref{prop:neff}, paid region by region.
Third, the label-free test never rejects under constancy and reliably detects large heterogeneity, but it can miss small heterogeneity that already breaks pooled calibration: with $K=10$ and a correlated shift of $0.2$, it rejects in $27\%$ of the repetitions while pooling fails in all of them. The test is a diagnostic, not a licence to pool. When regions are known, we calibrate region by region.

\section{Experimental details and additional results}
\label{app:details}

\paragraph{Training by LLP.}
The network is a ResNet-18 with a $3\times3$ stride-1 first convolution and no max-pooling, trained from scratch with the bag-level loss $-\sum_jp_{bj}\log\bar\pi_{bj}$, where $\bar\pi_b$ is the mean softmax output over the bag.
Training bags have 64 images and $\mathrm{Dirichlet}(\bm1)$ target compositions. They are fixed before training and formed from the training split only, whose labels serve this purpose alone.
Each step uses 8 bags. We train with SGD with Nesterov momentum $0.9$, weight decay $5\times10^{-4}$ and a one-cycle schedule with peak learning rate $0.1$ (15\% warm-up, cosine annealing), in mixed precision, for 200 epochs on CIFAR-10 and EuroSAT and 60 on SVHN. Augmentation consists of random translations of up to 4 pixels and, except for SVHN, horizontal flips. We use one training seed per data set, plus a second seed for SVHN.
Training took about 9 minutes per data set on one RTX 3090.
The splits for training, calibration pool and evaluation are: for CIFAR-10, 30{,}000 / 20{,}000 / 10{,}000 images (the last being the official test set); for EuroSAT (RGB, $64\times64$), $30\%$ / $60\%$ / $10\%$ of 27{,}000 images at random; for SVHN, the official training split (73{,}257 images) for training and the \texttt{extra} split (531{,}131) as calibration pool, with 50{,}000 \texttt{extra} images held out for evaluation. The official SVHN test split is used only for the shift experiment of \cref{sec:failures}.

\paragraph{Calibration bags.}
In every repetition, $n_{\mathrm{cal}}$ images are drawn without replacement from the pool and grouped into $n_{\mathrm{cal}}/N$ bags. For each bag we draw a target composition from $\mathrm{Dirichlet}(a\bm1)$ and counts from the corresponding multinomial, and take the images of each class without replacement; if a class runs out, the bag is completed with other classes. The calibration methods see only the realized proportions of each bag. Labels are used to form the bags, by the labeled oracles, and for evaluation.
Since the draw depends only on the labels and on independent randomness, the calibration images of a repetition are, given their labels, independent draws from the class laws whenever the pool is (the usual assumption about a data set). \Cref{ass:constancy} therefore holds exactly within a repetition; only the repetitions depend on each other, because they reuse one pool. When a class runs out, the realized compositions depart from the multinomial ones of \cref{prop:neff}(iii), so we always report realized effective sample sizes.
We use $n_{\mathrm{cal}}=16{,}000$ for Fashion-MNIST and CIFAR-10, $12{,}960$ for EuroSAT and $20{,}000$, $100{,}000$ or $400{,}000$ for SVHN. Scores are $s(x,k)=1-\hat\pi_k(x)$.

\paragraph{Methods.}
CP-LLP uses \cref{alg:cpllp} with the Hoeffding slack \eqref{eq:eps} or with the variance-adaptive slack of \cref{thm:pac}(b), with $\delta_1=\delta/4$. The labeled PAC oracle calibrates each class on the empirical distribution function of its own calibration scores, with the same two slacks, weights $1/n_k$ and the same sequential rule. Split conformal takes, for each class, the $\lceil(n_k+1)(1-\alpha)\rceil$-th smallest score, rounded up to the grid as for the other methods. Pseudo-label calibration is described in \cref{sec:protocol} and the adapted composition baseline below. All methods share the grid within an experiment: uniform on $[0,1]$ in the synthetic studies and logit-spaced elsewhere.

\paragraph{Failure rates.}
True coverage is estimated on the evaluation images. The sampling error of these estimates biases their minimum over classes downwards, by about $0.01$ with 2{,}000 images per class, so we also report failures with a tolerance of $0.02$.
EuroSAT has only about 270 evaluation images per class. Each repetition is therefore also evaluated on the 3{,}240 pool images it did not draw, which gives about 590 images per class on average (fewer for a class whose pool images a concentrated draw used up). These images come from the same population and are independent of that repetition's calibration. Even so, the noise remains visible: the sequential rule puts the worst class close to $1-\alpha$, and the labeled PAC oracle, valid by construction, appears to fail in some repetitions.

\paragraph{Fashion-MNIST.}
We split the 60{,}000 Fashion-MNIST training images into 30{,}000 for training, 20{,}000 for the calibration pool and 10{,}000 that join the official test set for evaluation, about 2{,}000 images per class.
The classifier (100 principal components, 2{,}000 random ReLU features and a softmax layer) is trained by LLP alone, with the bag-level KL loss on bags of 64 images with $\mathrm{Dirichlet}(\bm1)$ compositions, and reaches $84.8\%$ test accuracy.
In each of 60 repetitions per design, 16{,}000 calibration images are grouped into bags of $N\in\{50,200\}$ images with Dirichlet compositions of concentration $0.03$, $0.1$, $0.3$ or $1$, and thresholds are calibrated with $\alpha=\delta=0.1$ on the logit-spaced grid.

\begin{table}[t]
\centering
\caption{Fashion-MNIST, $N=50$, $\alpha=\delta=0.1$, 60 repetitions. $\neff$ is the mean over classes. Worst: mean worst-class coverage on the evaluation set. Fail: fraction of repetitions with worst-class coverage below $0.9$, raw / with tolerance $0.02$. The labeled methods use the instance labels of the same calibration images. Results with $N=200$ are similar (see text).}
\label{tab:fmnist}
\footnotesize\setlength{\tabcolsep}{3.5pt}
\begin{tabular}{lcccccc}
\toprule
& \multicolumn{2}{c}{$\mathrm{Dir}(0.03)$, $\neff=1193$} & \multicolumn{2}{c}{$\mathrm{Dir}(0.1)$, $\neff=828$} & \multicolumn{2}{c}{$\mathrm{Dir}(1)$, $\neff=197$} \\
\cmidrule(lr){2-3}\cmidrule(lr){4-5}\cmidrule(lr){6-7}
Method & Worst / fail & Size & Worst / fail & Size & Worst / fail & Size \\
\midrule
Pseudo-label & 0.851 / 1.00, 1.00 & 1.25 & 0.815 / 1.00, 1.00 & 1.17 & 0.664 / 1.00, 1.00 & 0.99 \\
Adapted composition & 0.999 / 0, 0 & 9.98 & 1.000 / 0, 0 & 10.00 & 1.000 / 0, 0 & 10.00 \\
CP-LLP, Hoeffding & 0.926 / 0, 0 & 1.72 & 0.936 / 0, 0 & 1.93 & 0.995 / 0, 0 & 9.75 \\
CP-LLP, Bernstein & 0.915 / 0, 0 & 1.58 & 0.921 / 0, 0 & 1.70 & 0.977 / 0, 0 & 8.11 \\
\midrule
Labeled PAC, Bernstein & 0.912 / 0, 0 & 1.53 & 0.911 / 0, 0 & 1.53 & 0.912 / 0, 0 & 1.53 \\
Labeled split conformal & 0.880 / 1.00, 0.52 & 1.37 & 0.880 / 1.00, 0.47 & 1.36 & 0.881 / 1.00, 0.35 & 1.36 \\
\bottomrule
\end{tabular}
\end{table}

CP-LLP never fails in the 960 calibrations (eight designs, two slacks, 60 repetitions), while pseudo-label calibration fails in every repetition of every design, with mean worst-class coverage between $0.64$ and $0.85$.
Set size follows $\neff_k$, as \cref{sec:aggregation} predicts. With $\neff_k\approx1{,}200$, CP-LLP with the variance-adaptive slack gives sets of $1.58$ labels, against $1.53$ for PAC calibration with the instance labels of the same images. The gap widens to $1.70$ at $\neff_k\approx830$ and $2.8$ at $\neff_k\approx450$ ($\mathrm{Dir}(0.3)$), and at $\neff_k\approx200$ the sets are close to trivial ($8.1$). With $N=200$ the pattern is the same: $1.62$, $1.83$, $3.57$ and $8.59$ labels against $1.53$.
The adapted composition baseline gives at least $9.8$ labels in every design.
Here constancy holds by construction, and the calibration pool limits $\neff_k$ to about $1{,}200$. In census applications bags contain thousands of pixels, but constancy has to be checked (\cref{sec:discussion}).

\paragraph{Networks: full results.}
\Cref{tab:g2} adds the Hoeffding slack and the $\mathrm{Dirichlet}(\bm1)$ designs to \cref{tab:main}; results with $N=200$ are similar.

\begin{table}[t]
\centering
\caption{Networks trained by LLP, $N=50$, $\alpha=\delta=0.1$, 60 repetitions per row; SVHN with 20{,}000 calibration images. Pseudo-label: mean worst-class coverage / failure rate. Other columns: mean set size. The two rightmost columns use the instance labels of the same calibration images; split conformal is not PAC and leaves some class below $0.90$ in most repetitions. Over all 4{,}800 network calibrations (including $N=200$ and SVHN with 100{,}000 and 400{,}000 images), CP-LLP falls below $0.9$ in six, all on EuroSAT with the Bernstein slack and none by more than $0.02$; on EuroSAT, labeled PAC calibration falls below $0.9$ in $8$--$27\%$ of the repetitions.}
\label{tab:g2}
\footnotesize\setlength{\tabcolsep}{3.2pt}
\begin{tabular}{llrcccccc}
\toprule
& & & & & \multicolumn{2}{c}{CP-LLP} & \multicolumn{2}{c}{Labels} \\
\cmidrule(lr){6-7}\cmidrule(lr){8-9}
Data & Dir & $\neff$ & Pseudo-label & Comp. & Hoeff. & Bern. & PAC-B & Split \\
\midrule
CIFAR-10 & 0.03 & 1199 & 0.87 / 1.00 & 9.96 & 1.49 & 1.37 & 1.32 & 1.17 \\
         & 0.1  &  826 & 0.83 / 1.00 & 10.00 & 1.62 & 1.45 & 1.32 & 1.17 \\
         & 0.3  &  456 & 0.79 / 1.00 & 10.00 & 3.12 & 2.34 & 1.32 & 1.17 \\
         & 1    &  198 & 0.75 / 1.00 & 10.00 & 9.89 & 8.35 & 1.33 & 1.17 \\
\midrule
EuroSAT  & 0.03 &  943 & 0.88 / 1.00 & 9.99 & 1.03 & 0.99 & 0.98 & 0.93 \\
         & 0.1  &  650 & 0.87 / 1.00 & 10.00 & 1.12 & 1.02 & 0.98 & 0.93 \\
         & 0.3  &  359 & 0.86 / 1.00 & 10.00 & 3.22 & 2.25 & 0.98 & 0.93 \\
         & 1    &  162 & 0.85 / 1.00 & 10.00 & 9.83 & 8.42 & 0.98 & 0.93 \\
\midrule
SVHN     & 0.03 & 1418 & 0.89 / 0.97 & 9.99 & 0.94 & 0.93 & 0.93 & 0.91 \\
         & 0.1  & 1007 & 0.89 / 1.00 & 10.00 & 0.95 & 0.94 & 0.93 & 0.91 \\
         & 0.3  &  594 & 0.89 / 1.00 & 10.00 & 1.53 & 1.00 & 0.93 & 0.91 \\
         & 1    &  314 & 0.88 / 1.00 & 10.00 & 7.81 & 5.86 & 0.93 & 0.91 \\
\bottomrule
\end{tabular}
\end{table}

With 100{,}000 and 400{,}000 SVHN calibration images ($\neff_k$ between $1{,}400$ and $29{,}000$ for $N\in\{50,200\}$), CP-LLP sets (Bernstein) have $0.91$--$0.93$ labels, against $0.91$--$0.92$ with labels. The difference shrinks as $\neff_k$ grows and is below $0.01$ labels at the largest calibration size. In the SVHN shift experiment (calibration on \texttt{extra}, evaluation on the test split), labeled PAC and split conformal calibration have worst-class coverage $0.78$--$0.82$ and fail in every repetition.

\paragraph{A second training seed.}
Retraining the SVHN network with another seed and repeating the calibration with 20{,}000 images gives the same picture: CP-LLP never fails, pseudo-labels fail in every repetition, and the CP-LLP (Bernstein) sets have $0.93$, $0.94$, $1.08$ and $5.87$ labels for the four concentrations with $N=50$, against $0.93$, $0.94$, $1.00$ and $5.86$ with the first seed.

\paragraph{The adapted composition baseline.}
\label{app:composition}
The sweep, Fashion-MNIST and the network benchmarks include the following adaptation of \citet{zhang2022llpfc} and \citet{sesia2025adaptive}, which uses the same bags and proportions as CP-LLP.
The calibration bags are split at random into groups of $K$, and the $B \bmod K$ leftover bags are dropped. Within a group, the instances of its $j$-th bag receive the noisy label $j$, so the group becomes a $K$-class problem with the known contamination matrix $M_{jl}=p_{jl}$. In each group we compute the unmixed curves and the finite-sample correction of the adaptive label-conditional rule of \citet[Algorithm~1, Eqs.~14--18]{sesia2025adaptive}, with $c(n)$ computed by Monte Carlo (and its asymptotic form above $5{,}000$ points).
Their method assumes a single matrix $M$. To use all groups, we average the per-group curves with weights proportional to $1/\sum_lV_{kl}^2/N_l$ and combine the per-group corrections in quadrature, as if the groups' errors were independent; this favors the baseline. One threshold per class is then taken on the grid. Combining the corrections by their weighted mean instead, which does not shrink with the number of groups, gave trivial sets in all 120 sweep configurations. Groups with $\mathrm{cond}(M)>10^6$ are dropped.
This pooling is our construction and has no guarantee. Within one group, the guarantee of \citet{sesia2025adaptive} is label-conditional coverage in expectation over the calibration data, not a PAC statement.

\subsection{EuroSAT bags formed by location}
\label{app:observed-bags}
\label{sec:real-bags}

To evaluate calibration with geographic bags, we used the coordinates of the original multispectral EuroSAT images to group the images into $25$~km cells across Europe. A ResNet-18 is trained by LLP, as in \cref{sec:protocol}, on the images of a random half of the cells; it reaches $91.9\%$ accuracy on the others. The 362 remaining cells with at least 10 images ($11{,}727$ images, median 21 per cell) are the bags. Their compositions are those of the landscape: the largest class makes up $0.68$ of a bag on average, and highways and industrial areas are concentrated in a few cells. In each of 200 repetitions, half of the images of every cell form its calibration bag, of which only the realized proportions are used, and the other half serve for evaluation. Across classes, $\neff_k$ ranges from $89$ to $617$.

The test in \cref{prop:test} rejects constancy across UTM zones in every repetition. Nevertheless, when calibration and evaluation images come from the same cells, empirical coverage remains close to or above the target. Some class falls below $0.9$ in about $1\%$ of the repetitions with bound (b), and never with bound (a) or with the tolerance. Labeled PAC calibration of the same images behaves alike, with about $1\%$ raw failures; the mean worst-class coverage is $0.926$--$0.927$ for both. Pseudo-label calibration fails in every repetition ($0.844$). The difference between the two methods appears in the mean set size, with $3.02$ labels for CP-LLP and $1.12$ for labeled PAC. Two classes have effective sample sizes below the transition described in \cref{sec:aggregation}. Region-wise calibration is nearly trivial here ($9.6$ labels), because few zones have enough bags.

Calibrating on half of the \emph{cells} and evaluating on the other half asks a different question: coverage in new places. Here labeled PAC fails as often as CP-LLP ($74\%$ and $73\%$ of the repetitions, $56\%$ and $59\%$ with the tolerance), and split conformal falls below $0.9$ on average for some classes. Images of one cell are not independent draws, so a guarantee for new places needs cells, not images, as the sampling unit, with or without labels (\cref{sec:discussion}).

\end{document}